\documentclass[11pt]{article}
\usepackage[preprint]{acl}
\usepackage{times}
\usepackage{latexsym}
\usepackage[T1]{fontenc}
\usepackage[utf8]{inputenc}
\usepackage{microtype}
\usepackage{inconsolata}
\usepackage{graphicx}
\usepackage{booktabs}
\usepackage{amsmath}
\usepackage{xcolor}
\usepackage{float}
\usepackage[section]{placeins}
\usepackage{etoolbox}
\makeatletter\apptocmd{\thebibliography}{\raggedright}{}{}\makeatother %


\newcommand{\sys}{MAG}

\title{\texorpdfstring{MAG: Unifying Retrieval, Reranking, and Search Planning\\ through Shared Parameters\\[4pt]{\normalfont\normalsize \href{https://huggingface.co/DeepLethe/MAG-4B}{\textcolor{darkblue}{Hugging Face}}\quad\textcolor[gray]{0.78}{\rule[-0.11em]{0.55pt}{0.86em}}\quad \href{https://github.com/deeplethe/mag}{\textcolor{darkblue}{GitHub}}\quad\textcolor[gray]{0.78}{\rule[-0.11em]{0.55pt}{0.86em}}\quad \href{mailto:info@deeplethe.com}{\textcolor{darkblue}{Email us}}\rule[-8pt]{0pt}{8pt}}}{MAG: Unifying Retrieval, Reranking, and Search Planning through Shared Parameters}}

\author{\begin{tabular}[t]{@{}c@{}}\fontsize{10.5}{13}\selectfont\textbf{Dongxu Yang\textsuperscript{\textdagger}} \\ {\normalfont\fontsize{10.5}{13}\selectfont DeepLethe} \\ {\normalfont\fontsize{10.5}{13}\selectfont\ttfamily{wayland0916@gmail.com}}\end{tabular}\hspace{2em}\begin{tabular}[t]{@{}c@{}}\fontsize{10.5}{13}\selectfont\textbf{Yuyu Luo} \\ {\normalfont\fontsize{10.5}{13}\selectfont The Hong Kong University of} \\ {\normalfont\fontsize{10.5}{13}\selectfont Science and Technology (Guangzhou)} \\ {\normalfont\fontsize{10.5}{13}\selectfont\ttfamily{yuyuluo@hkust-gz.edu.cn}}\end{tabular}\hspace{2em}\begin{tabular}[t]{@{}c@{}}\fontsize{10.5}{13}\selectfont\textbf{Youmin Chen} \\ {\normalfont\fontsize{10.5}{13}\selectfont Shanghai Jiao Tong University} \\ {\normalfont\fontsize{10.5}{13}\selectfont\ttfamily{chenyoumin@sjtu.edu.cn}}\end{tabular} \\ \noalign{\vskip 12pt} \begin{tabular}[t]{@{}c@{}}\fontsize{10.5}{13}\selectfont\textbf{Ying Zhao} \\ {\normalfont\fontsize{10.5}{13}\selectfont Tsinghua University} \\ {\normalfont\fontsize{10.5}{13}\selectfont\ttfamily{yingz@tsinghua.edu.cn}}\end{tabular}\hspace{4em}\begin{tabular}[t]{@{}c@{}}\fontsize{10.5}{13}\selectfont\textbf{Xiaojian Liao} \\ {\normalfont\fontsize{10.5}{13}\selectfont Beihang University} \\ {\normalfont\fontsize{10.5}{13}\selectfont\ttfamily{liaoxj@buaa.edu.cn}}\end{tabular}}

\begin{document}
\maketitle
{\renewcommand{\thefootnote}{\textdagger}\footnotetext{Corresponding author.}}

\begin{abstract}
Agentic retrieval-augmented generation (RAG) often assigns retrieval, reranking, and search planning to separate models. We ask how far these stages can specialize through their inputs and computational depth while sharing one set of weights. In multi-hop search, the agent's current query often names the entity that connects a passage to the original question. On identical candidate sets from later hops in MuSiQue, a 12-layer reranker given both the question and the query outperforms a 32-layer reranker given the question alone (54.0\% vs.\ 50.0\% recall@10 on previously uncited evidence). Masking that entity drops the 12-layer score to 43.5\%. A shallow filter lets us rescore just 20 of 100 passages at full depth, cutting reranking time by 26\% at similar final recall. We test parameter sharing in \textbf{\sys{}}, which uses the first four layers of one 4B model for retrieval, twelve for filtering, and all 32 for rescoring and planning. \sys{} achieves 94.85\% final recall@10 on MuSiQue. Training separate task adapters improves test recall by 0.7 percentage points but raises peak GPU memory from 13.7 to 20.9\,GB when the adapters are merged for inference.
\end{abstract}

\section{Introduction}

A search agent can find the right passage and lose it during reranking. Consider the question \emph{When was the author of} The Three-Body Problem \emph{born?} The agent first learns that Liu Cixin wrote the novel. It then searches for \emph{Liu Cixin's date of birth}. A biography that gives the date may never mention the novel. A reranker given only the original question must recover the very connection the agent just made.

\begin{figure}[t]
\centering
\includegraphics[width=0.94\columnwidth]{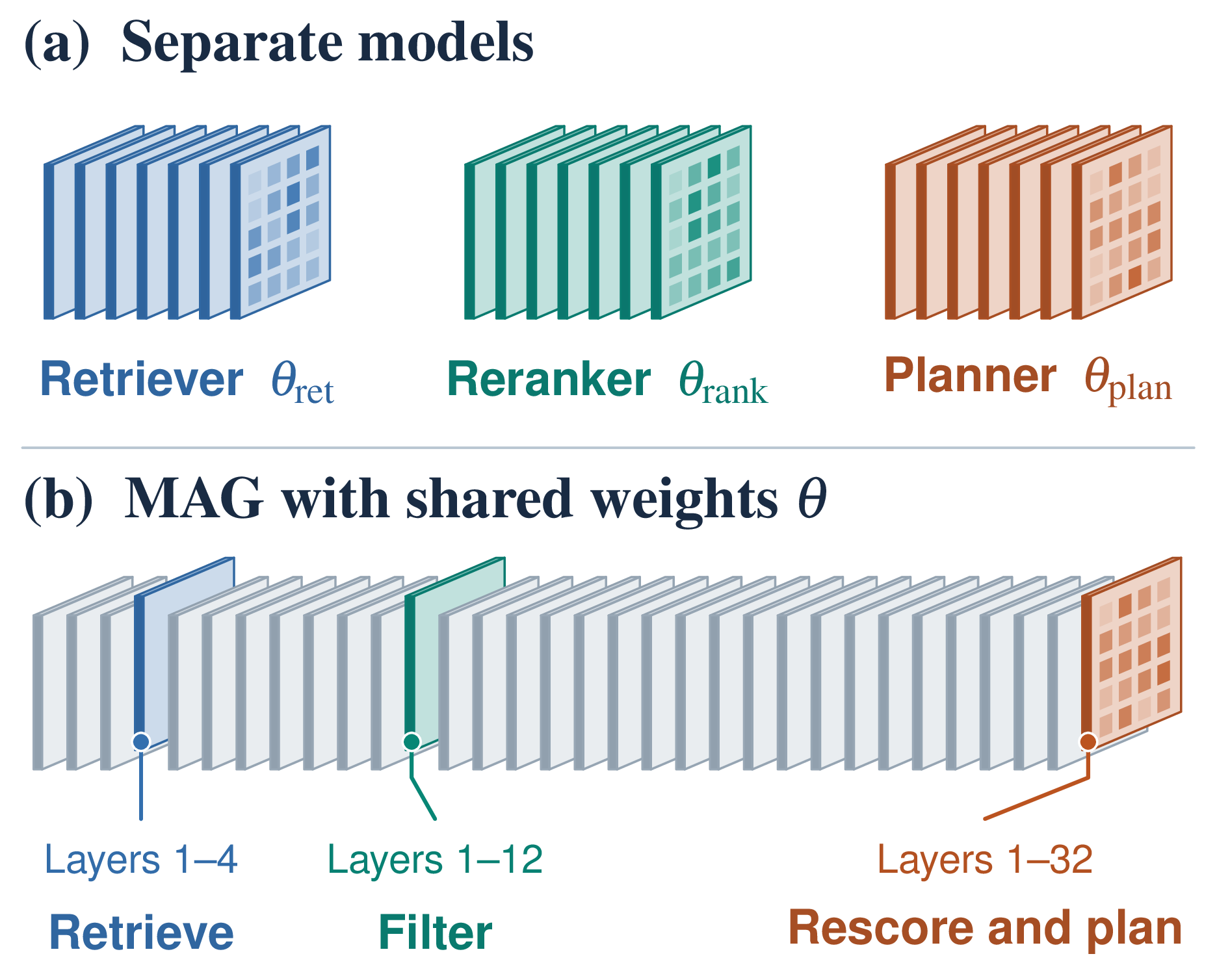}
\caption{Stage specialization in a modular pipeline (a) and in \sys{} (b). A single set of weights $\theta$ supports retrieval at layer 4, filtering at layer 12, and rescoring and planning at layer 32.}
\label{fig:overview}
\end{figure}

In multi-hop RAG, the agent forms new queries from what it learns \citep{lewis2020rag,trivedi2023ircot}. The retriever sees the latest query, but the reranker may see only the original question. In this example, the missing name is the \emph{bridge entity} that connects the biography to the question \citep{yoon2026bridge}. The agent could pass the name along in its query, sparing the reranker the work of inferring it.

In the modular design of Figure~\ref{fig:overview}a, the retriever, reranker, and planner differ along three dimensions. Each stage receives different \emph{information}, uses a different amount of \emph{computation}, and learns its own \emph{parameters}. Prior work has shared weights between ranking and generation \citep{yu2024rankrag} or retrieval and generation \citep{muennighoff2025gritlm}. We study these choices jointly across the search loop. \emph{If stages specialize through their inputs and computational depth, how much retrieval quality can a shared model retain, and what does it save at inference?}

\paragraph{Information.} We first vary what the reranker sees. For each of 1,320 later-hop searches on the MuSiQue development set \citep{trivedi2022musique}, we rerank the same candidates and measure recall@10 of gold passages the agent has yet to cite. With the question alone, increasing depth from 12 to 32 layers raises recall from 42.7\% to 50.0\%. At 12 layers, adding the current query to the question raises recall to 54.0\%. Masking the bridge entity in that query brings recall back to 43.5\% (Figure~\ref{fig:q60}).

We next pool passages across searches and score each with the question and the query that retrieved it. Across two agents and three datasets, this local context comes within 0.4 points of using the full query history (Table~\ref{tab:ext2}).

Assembling a complete evidence set poses a different problem. Ten biographies giving the right date may still leave the reader without a source linking Liu Cixin to the novel. A record of established facts helps identify such gaps. Withholding this record only during final ranking, repair, and selection reduces final recall@10 by 3.3 points on two-hop MuSiQue questions and 10.9 on four-hop questions (Table~\ref{tab:shop}).

\paragraph{Computation.} Once the input is fixed, how much computation does a relevance judgment require? A filter can keep several biographies of Liu Cixin in any order. A reranker must put those that give his birth date ahead of those that do not. The filter can therefore tolerate ranking errors as long as the right passage survives.

We first isolate this distinction in a single search on the original question, before any facts have accumulated. On MuSiQue, scoring all 100 passages at layer 12 yields 65.3\% recall@10, compared with 70.6\% at layer 32. Rescoring only the top 20 at full depth recovers most of the gap (69.7\%, Table~\ref{tab:firststage}). In the full search loop, this policy cuts reranking time per search from 860 to 635\,ms with similar final recall@10 (Tables~\ref{tab:ttest} and~\ref{tab:ttestdiff}).

\paragraph{Parameter sharing.} The agent can supply the missing information, and a model can vary computation by reading out decisions at different depths. This suggests a way for stages to specialize within one network (Figure~\ref{fig:overview}b). Sharing weights introduces a further constraint. The early layers must encode passages for indexing before a question is known, yet those same layers must support judgments about a passage in light of a specific question. Training for one role can impair the other.

We test whether these roles can coexist in \textbf{\sys{}} (\emph{Model as RAG}). We train one adapter jointly across stages and merge it into Qwen3.5-4B \citep{qwen35}. Figure~\ref{fig:method} shows how \sys{} uses two representations of the search state. At turn $t$, \sys{} retrieves passages for the current query $q_t$ by combining layer-4 token similarities with BM25. The relation chain $S_{t-1}$ records the facts established so far, including bridge entities and their sources. Both the layer-12 filter and the 32-layer reranker read this chain alongside the question $Q$ and a candidate passage. The agent uses the ten retained passages to update the chain and plan its next move. When search ends, \sys{} ranks evidence across turns for a downstream reader.

\paragraph{What does sharing cost?} We compare \sys{} with three adapters trained separately for retrieval, relevance judgments, and agent reasoning using the same backbone and examples. Separate adapters improve final recall@10 by 0.7 percentage points on the MuSiQue test set (95\% confidence interval, 0.1 to 1.2). Merging them for inference requires two model copies and raises peak GPU memory from 13.7 to 20.9\,GB. Serving them unmerged on one backbone increases latency from 7.3 to 10.2 seconds per question (\S\ref{sec:roles}, Appendix~\ref{sec:training}).

To test the value of dedicated retrieval models, we replace \sys{}'s retriever and reranker with BGE models while keeping the agent and final stages fixed. In this paired run, \sys{} leads on the agent's evidence list (90.9\% vs.\ 84.4\% recall@10). After refinement, both reach 94.7\% (Tables~\ref{tab:stack} and~\ref{tab:qwenstack}). BGE saves one second per question but uses 3.5\,GB more peak memory.

In the main evaluation, \sys{} averages 94.85\% final recall@10 over two runs on 1,000 MuSiQue questions (Table~\ref{tab:main}). The stages can thus specialize through their inputs and depth while sharing weights. Separate adapters offer a modest recall gain, and the BGE models offer lower latency. We release the model and code.

\section{Related Work}

\paragraph{Information across hops.} Agents that interleave search with reasoning \citep{trivedi2023ircot}, learn when to search \citep{jin2025searchr1,song2025r1searcher}, or train on retrieval chains \citep{wang2025corag} improve multi-hop question answering over single-step retrieval. Other approaches build structured indexes offline and use frontier models to search them in agentic settings \citep{gutierrez2025hipporag2,sag2}. As an agent learns from earlier searches, which of its findings should it pass to the reranker?

Multi-hop retrievers have long conditioned each hop on information retrieved earlier \citep{khattab2021baleen,xiong2021mdr,zhang2024beam}. More recent work incorporates an agent's reasoning into rerankers \citep{sharifymoghaddam2026acare} or retrievers \citep{chen2026agentir}. Closest to our work, \citet{yoon2026bridge} show that rerankers can demote later-hop evidence when the query omits the bridge entity that makes it relevant. They address this by supplying the entity through a generated reasoning chain, while \citet{bacellar2026bridgerag} provides the bridge passage directly, both in a single pass. In a multi-turn search, the agent may already have named the entity in its query. We examine when this local cue suffices to score a passage and when assembling evidence across turns benefits from a record of established facts (\S\ref{sec:chain}).

\paragraph{Computation for filtering and ranking.} Early-exit methods exploit the fact that many inputs can be processed without traversing the entire network \citep{xin2020deebert}. Early exits can accelerate cross-encoders \citep{xin2020earlyranking,busolin2025see}. LLM rerankers retain much of their performance with fewer layers \citep{tran2025corer}, and relevance signals can peak at intermediate layers \citep{chen2026whererelevance}. Other approaches reduce ranking cost by pruning candidates \citep{soldaini2020cascade}, selecting an output layer within a reranker \citep{bgelayerwise}, or retrieving from intermediate representations using a separately trained retriever \citep{lin2025lrag} or an additional module \citep{shi2026urag}. A shallow layer can misorder two retained passages without affecting the final result, since a deeper pass can correct the order. A passage discarded by the filter never reaches that pass. We therefore evaluate the same shallow layer as a filter and as a ranker (\S\ref{sec:depth}).

\paragraph{Parameter sharing across stages.} A modular system can retrieve with BM25 \citep{robertson2009bm25} or late interaction \citep{khattab2020colbert}, then rerank with a cross-encoder \citep{nogueira2019passage} or a large language model \citep{sun2023rankgpt}. RankRAG \citep{yu2024rankrag} and Self-RAG \citep{asai2024selfrag} combine ranking or critique with generation while retaining an external retriever. Self-Retrieval \citep{tang2024selfretrieval}, RetroLLM \citep{li2025retrollm}, GritLM \citep{muennighoff2025gritlm}, and OneGen \citep{zhang2024onegen} integrate retrieval with generation. In \sys{}, each role has its own input and a fixed depth. The layers that encode the corpus also participate in every relevance judgment and planning decision. We measure the cost of tying these roles together by comparing joint training with separately trained adapters on the same backbone (\S\ref{sec:roles}).

\section{MAG}
\label{sec:method}

\begin{figure*}[t]
\centering
\includegraphics[width=0.9\textwidth]{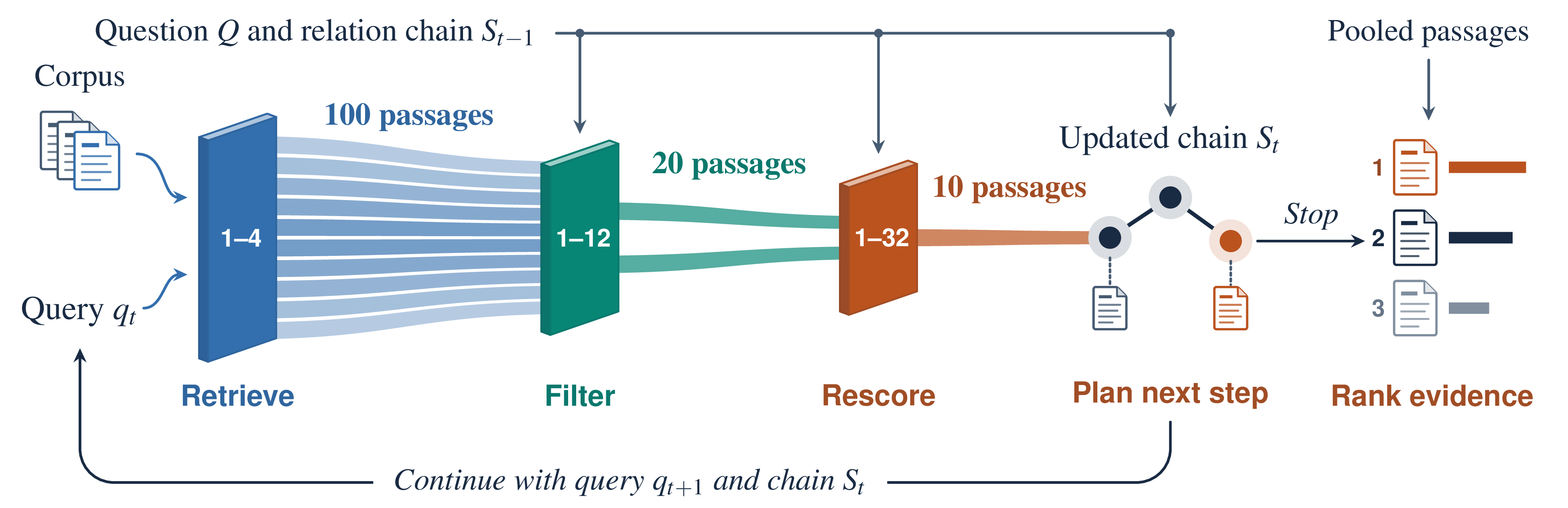}
\caption{One search turn in \sys{}. The query $q_t$ guides retrieval. The question $Q$ and relation chain $S_{t-1}$ guide filtering and rescoring. Each plane shows the layers used in a separate call to the same model. Each band represents ten passages. The agent updates the chain and either issues a new query or ranks the pooled evidence.}
\label{fig:method}
\end{figure*}

Given a question $Q$ and a corpus $\mathcal{D}$, \sys{} returns a ranked list of evidence passages. Figure~\ref{fig:method} shows one turn. The query and the relation chain carry information between calls. Each call starts at the first layer of the same network and runs to the depth assigned to its task. \sys{} is built on Qwen3.5-4B \citep{qwen35}, a 32-layer model with hidden size 2560 in which every fourth layer uses full attention and the others linear attention.

\subsection{Information across turns}

At turn $t$, the agent uses all 32 layers to write a query $q_t$. This query guides retrieval over $\mathcal{D}$. To judge a candidate $d$, the model reads $(Q, S_{t-1}, d)$, where $S_{t-1}$ is a relation chain linking each established fact to a supporting passage. Initially $S_0$ is empty. The query describes the current target. The chain records how that target relates to the original question. In our running example, $q_t$ requests Liu Cixin's birth date and $S_{t-1}$ links him to the novel.

The agent reads the ten passages returned by the reranker. At full depth it updates the chain to $S_t$ with supported facts and their sources, then decides whether to stop or issue $q_{t+1}$. The agent runs for up to eight turns. On MuSiQue, the agent averages 2.7 searches per question.

A query can name the right entity yet omit the evidence linking it to $Q$. \sys{} therefore supplies the chain to both scoring passes. Section~\ref{sec:chain} compares this choice with giving the reranker $Q$ alone or $Q$ and $q_t$.

\subsection{Computation within a turn}

\paragraph{Retrieval at layer 4.} For first-stage retrieval, we apply late interaction \citep{khattab2020colbert} to the layer-4 hidden states of the shared model, passed through its final normalization. Let $e_i(x)$ be the first 128 dimensions of the normalized state of token $i$ in text $x$. A learned projection head gives no significant improvement (Appendix~\ref{sec:training}). Passages are encoded once at indexing, and a query passes through the first four layers. For query $q$ and passage $d$, let $i$ and $j$ range over their respective token positions. The MaxSim score averages the best match for each query token.
\begin{equation}
m(q,d)=\frac{1}{|q|}\sum_i \max_j \operatorname{sim}\bigl(e_i(q),e_j(d)\bigr).
\end{equation}
Let $b_t(d)$ be the BM25 score for $q_t$ and $d$. We standardize each score separately with $z$ and keep the 100 highest-scoring passages under
\begin{equation}
u_t(d)=z\bigl(m(q_t,d)\bigr)+0.3\,z\bigl(b_t(d)\bigr).
\end{equation}
BM25 adds little cost and complements dense retrieval on exact matches.

\paragraph{Filtering and rescoring.} For $x=(Q,S_{t-1},d)$, write $a_\ell(w \mid x)$ for the final-position logit of token $w$ at layer $\ell$. At $\ell\in\{12,32\}$ we use the model's final normalization and output head. The relevance score is the logit difference
\begin{equation}
r_\ell(x)=a_\ell(\textrm{yes}\mid x)-a_\ell(\textrm{no}\mid x).
\end{equation}
We score all 100 passages with $r_{12}$, stopping after layer 12. A separate full forward pass scores the top 20 with $r_{32}$ and returns the best ten to the agent. The filter determines which passages survive. Only the full-depth scores determine their order. Relative to full-depth scoring of all 100 passages, this allocation reduces reranking time by 26\% at similar final recall (\S\ref{sec:depth}).

\subsection{Ranking evidence across turns}

When the agent stops at turn $T$, uncited passages may still support a missing hop. \sys{} revisits the search results using all 32 layers and the final chain $S_T$.

\paragraph{Pool ranking.} The agent's citations are a limited set of evidence. We broaden the pool with all passages the agent retrieved, BM25 searches built from the relation chain and one round of expansion from the top passages, and score it pointwise with the same relevance prompt, conditioned on the chain.

\paragraph{Repair.} The model examines the five top passages and decides whether a hop remains unsupported. If so, it writes up to three queries, whose best results join the pool.

\paragraph{Selection.} Finally, four greedy next-hop steps order the top 24 passages, each selecting the passage that best supplies the next missing fact given those already selected. We run two candidate orderings and fuse the result with the pointwise scores.

\subsection{Parameter sharing and joint training}

All stages use the same weights $\theta$, obtained by merging one rank-64 LoRA adapter \citep{hu2022lora} into the backbone. We adapt the query, key, value and output projections of the eight full-attention layers and the three feed-forward projections of all 32 layers. The adapter has 84.9M trainable parameters (1.8\% of the model). There are no stage-specific parameters.

\paragraph{Retrieval loss.} Retrieval training also changes the early representations used for ranking and planning. On retrieval steps, we use a contrastive cross-entropy loss over MaxSim scores for one positive and seven hard negatives mined by BM25. For layers 1--4, we add an anchor with weight 10. It measures the mean squared deviation from the states of the frozen initial adapter, normalized by the energy of those reference states. This trades a small loss in retrieval recall for better relevance judgments (Appendix~\ref{sec:training}).

\paragraph{Joint supervision.} We train the adapter on the training splits of MuSiQue \citep{trivedi2022musique}, 2WikiMultihopQA and HotpotQA, which supply about three-fifths, one-third and the rest of the examples. We bootstrap an agent from a small set of demonstrations. We repeatedly run it on training questions, keep trajectories that recover every gold passage, and retrain it on these successes. We use the resulting trajectories to train a fresh adapter. After two stages of 4,000 and 1,200 steps, we devote the final 1,200 steps to six example types in 24-step cycles (Table~\ref{tab:training}). These cover search trajectories, relevance pairs scored at both depths or at the exit alone, retrieval queries, selection states and repair examples. No evaluation or development question is used for training, as checked by question identifier and text. Appendix~\ref{sec:training} gives data sizes and hyperparameters.

\subsection{Serving on one GPU}

One vLLM engine \citep{kwon2023vllm} holds one copy of $\theta$ on a single 24\,GB GPU. The encoder and filter stop at their assigned layers. We stream the reranked passages after each search, the agent's evidence list when it stops, and the rankings after pooling and selection. We report both the list available when search stops and the final list because later stages can correct earlier ranking errors (\S\ref{sec:firststage}).

\section{Experiments}

We ask what information each stage needs (\S\ref{sec:chain}), how much depth (\S\ref{sec:depth}), whether separate models help once both are available (\S\ref{sec:firststage}), and how well the resulting system performs (\S\ref{sec:results}).

\subsection{Experimental setup}
\label{sec:setup}

\paragraph{Data.} Our main evaluation is on MuSiQue \citep{trivedi2022musique} in the setting of recent retrieval work \citep{gutierrez2025hipporag2,sag2}: 1{,}000 test questions of two to four hops over 11{,}656 passages. All design decisions used a separate development set of 598 MuSiQue questions with its own corpus. We also evaluate on HotpotQA \citep{yang2018hotpotqa} and 2WikiMultihopQA \citep{ho2020twowiki}, whose training splits were used in training, and on two unseen sets: NQ \citep{kwiatkowski2019nq}, which is single-hop, and MultiHop-RAG \citep{tang2024multihoprag}, which is news. \sys{} uses the same settings throughout (Appendix~\ref{sec:evaldetails}).

\paragraph{Metrics.} Recall@$k$ is the fraction of gold passages in the top $k$, averaged over questions; All@10 is the fraction of questions with all gold passages in the top 10. Brackets give 95\% bootstrap intervals over questions unless stated otherwise.

\paragraph{Baselines.} Agentic SAG2 \citep{sag2} is, to our knowledge, the strongest published system in this setting: a frontier API model (gpt-6.1-sol) searches a structured index whose passages are scored by a hosted decision model (Jev). We use the results published by its authors, which their repository gives as its best historical results, including those of a variant with an open agent, Qwen3.6-35B-A3B. On our own hardware we run two open agents with bge-m3, BM25 and bge-reranker-v2-m3 as the search tool: IRCoT \citep{trivedi2023ircot} with the base Qwen3.5-4B, untrained, and Search-R1 (7B) \citep{jin2025searchr1}.

\subsection{What information does each stage need?}
\label{sec:chain}

\begin{table}[t]
\centering
\small
\setlength{\tabcolsep}{2.6pt}
\begin{tabular}{lccccc}
\toprule
 & \textbf{No} & \multicolumn{4}{c}{\textbf{Question, and}} \\
\cmidrule(lr){3-6}
 & \textbf{reranker} & \textbf{--} & \textbf{own query} & \textbf{all queries} & \textbf{state} \\
\midrule
\multicolumn{6}{l}{\emph{Inside the search}} \\
\sys{} & 85.6 & 78.1 & \textbf{88.3} & -- & 87.6 \\
\midrule
\multicolumn{6}{l}{\emph{After the searches}} \\
\sys{} & 87.2 & 72.6 & 87.8 & 87.2 & \textbf{90.3} \\
IRCoT & 78.5 & 77.5 & 86.0 & \textbf{86.3} & -- \\
Search-R1 & 70.5 & 70.2 & 75.4 & \textbf{75.6} & -- \\
\bottomrule
\end{tabular}
\caption{Recall@10 under different reranking conditions. \emph{Own query} is the query used to retrieve a passage. \emph{No reranker} retains the search tool's or agent's original order. \emph{Inside the search} reranks the agent's list with 12-layer judges, each trained for its input (test). \emph{After the searches} jointly reranks passages from all searches using \sys{}'s judge (development) or the untrained Qwen3-Reranker-4B for IRCoT and Search-R1 (test).}
\label{tab:reads}
\end{table}

\begin{figure*}[t]
\centering
\includegraphics[width=0.96\textwidth]{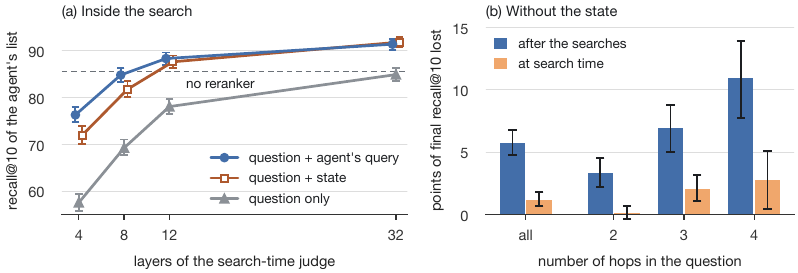}
\caption{MuSiQue test questions. (a) The agent's list when only the search-time judge changes; each judge is trained for its depth and input (numbers and judging times: Table~\ref{tab:rquery}). (b) Loss of final recall@10 when the state is removed from the stages after the searches or from the search-time judge, by number of hops (Table~\ref{tab:shop}). Error bars are 95\% intervals.}
\label{fig:stage}
\end{figure*}

What must a reranker receive to judge relevance? Table~\ref{tab:reads} compares the stages. The question alone is insufficient for either. During a search, the agent's current query suffices; when passages from all searches are ranked jointly, the queries recover most of what the question lacks and the search state adds more. In \sys{} the state is the agent's relation chain, and the \emph{search record} is what accumulates across searches: the queries and the state.

\paragraph{Why the question is not enough.} A multi-hop question $Q$ has hops $1,\dots,H$. Hop $h$ asks for a relation $r_h$ of the entity $b_{h-1}$ found at the previous hop, the \emph{bridge} ($b_0$ is given in $Q$). A passage $d$ is evidence for hop $h$ if it expresses $r_h$ for this bridge,
\[ y_h(d)=\phi(d;\,r_h,\,b_{h-1}), \qquad b_{h-1}=\psi(E_{<h}), \]
where $E_{<h}$ is the evidence of earlier hops. $Q$ need not identify $b_{h-1}$, and a passage may mention it without establishing that it is the entity the question is about. A judge that reads only $Q$ and $d$ may recognize the relation but not the bridge, and no depth recovers information absent from its input. Our first prediction (P1) is that question-only reranking is less effective on later-hop evidence. A judge that also reads the search state can match both. Our second prediction (P2) is that removing or corrupting the bridge in the state substantially reduces its performance, whereas changing the relational wording has a smaller effect.

\begin{figure}[t]
\centering
\includegraphics[width=\columnwidth]{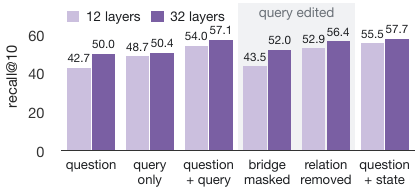}
\caption{Information supplied by the query: recall@10 of previously uncited evidence. All judges score the same candidates from 1{,}320 later-hop searches in the development set. Shaded: question + query with the query edited.}
\label{fig:q60}
\end{figure}

\paragraph{Inside the search, the agent's query is enough.} Figure~\ref{fig:stage}a varies only the judge's input during search. As P1 predicts, a question-only judge does not improve the agent's list at any depth. A judge given the query the agent has just written outperforms the state-conditioned judge at 4 and 8 layers and matches it from 12 layers on: the query already carries the bridge. About 60\% of the agent's later-hop queries name the previous hop's entity explicitly, and about 70\% at least partially. On fixed candidate pools, masking the entity in the query removes nearly all of its gain over the question (at 12 layers, from 54.0 to 43.5), whereas removing its relation words costs one point (Figure~\ref{fig:q60}; Appendix~\ref{sec:rquery}).

The state still adds a small benefit: 1.5 points at 12 layers on fixed pools ([0.5, 2.6]) and 2.6 within \sys{}'s own cascade ([1.3, 3.9], development set; Appendix~\ref{sec:rquery}), so \sys{} keeps it in both stages. Judges built on Qwen3.5-2B and Gemma-3-4B \citep{gemma3} show the same pattern (Appendix~\ref{sec:xfam}). The final list changes little with this choice, since later stages rerank (Table~\ref{tab:ttest}).

\paragraph{After the searches, the search record becomes important.} Pool ranking, repair and selection operate on passages from all searches. Without the state, they lose 5.7 points of final recall@10 ([4.7, 6.7]; Figure~\ref{fig:stage}b), from 3.3 on two-hop to 10.9 on four-hop questions, and training without the state does not avoid this (Appendix~\ref{sec:sstage}). The agent's queries recover most of the loss and the state adds 2.5 points more (Table~\ref{tab:reads}; Appendix~\ref{sec:magpool}); the final query alone is insufficient (Appendix~\ref{sec:carriers}).

\paragraph{The same holds for other agents.} We pooled all passages retrieved by IRCoT with the base 4B model and by Search-R1 and reranked them with the untrained Qwen3-Reranker-4B. Adding the agent's queries to the question raises recall@10 by 8.8 points for IRCoT ([7.5, 10.1]) and 5.5 for Search-R1 ([4.4, 6.4]; Table~\ref{tab:reads}), and by 16.6 and 7.6 on 2WikiMultihopQA. Giving each passage only the query that retrieved it does as well (Appendix~\ref{sec:ext}).

\paragraph{The state acts primarily through the bridge.} As P2 predicts, replacing the bridge in the state with another entity of the same type lowers the judge's AUC about as much as removing the state: by 0.161 and 0.147 on constructed later-hop pairs, and by 0.063 and 0.065 on pairs from \sys{}'s own MuSiQue searches. Removing the relation words costs 0.007 and 0.015. Only 40\% of relevant MuSiQue passages mention the bridge, and they account for most of the dependence (0.130 against 0.016). Models we did not train, including an XLM-R cross-encoder and Mistral-7B \citep{jiang2023mistral}, depend on the bridge in the same way; Appendix~\ref{sec:mech} examines where the network reads it.

\paragraph{The benefit is specific to chained questions.} Removing the state costs 3.0 points of final recall@10 on 2WikiMultihopQA, 2.0 on FRAMES and 0.7 on HotpotQA, and nothing significant on MultiHop-RAG. Comparison questions, which have no bridge, show no measurable loss (Appendix~\ref{sec:hsets}).

\subsection{How much depth does a judge need?}
\label{sec:depth}

How many layers does a relevance judge need when it has the search state? We truncate the model to its first $k$ layers and train each truncated judge independently with the same pairs and loss (Figure~\ref{fig:depth}; Appendix~\ref{sec:chaindepth}). Pair-level quality saturates at 16 layers; at 12 layers, 38\% of the forward time, AUC is 0.995 against 0.998.

Pair-level AUC, however, overstates shallow judges in the search loop of Figure~\ref{fig:stage}a, where 100 candidates must be ranked: 4- and 8-layer judges fall below no reranker even with the state, and a 12-layer judge alone is 3.6 points of recall@10 below \sys{}'s cascade. All 32 layers on every candidate match the cascade but take a third more time. The same holds for \sys{}'s jointly trained exit: its AUC is close to full depth (0.992 against 0.996), yet on a single search its recall@10 is 5.3 points lower, and rescoring its top 20 at full depth recovers most of the gap (Table~\ref{tab:firststage}). \sys{} therefore uses the exit only as a filter.

\subsection{Do separate models add anything?}
\label{sec:firststage}\label{sec:roles}\label{sec:speed}

If the stages receive the information and depth they need, do separate models still help? We keep \sys{}'s agent and final stages and replace its retriever and reranker with bge-m3 \citep{chen2024bgem3} and bge-reranker \citep{bgererankerm3} (the \emph{bge stack}; Tables~\ref{tab:stack} and~\ref{tab:qwenstack}).

\paragraph{The final list is no better.} Both pipelines reach 94.7 recall@10 on the test questions. On a single search, the separate models are stronger: with the same BM25 fusion, bge-m3 exceeds the layer-4 retriever by 7.9 points of recall@10, and bge-reranker the layer-12 exit by 3.0 (Appendix~\ref{sec:fsapp}). These local advantages do not survive the later searches and stages. What matters is the trained 4B model in the other stages: with an untrained 4B agent, the same search tool reaches only 78.3 (IRCoT, Table~\ref{tab:main}).

\paragraph{A 4B reranker improves the agent's list.} The agent's evidence list, available in about half the time of the final list, is 6.5 points of recall@10 above the bge stack's ([5.0, 8.0]) and 2.4 above that of a newer pair of 0.6B models ([1.2, 3.6]; Appendix~\ref{sec:fsapp}). Fine-tuned on the same relevance pairs, bge-reranker stays 3.7 points behind ([1.7, 5.6], development set; Appendix~\ref{sec:baselines}). The gain comes from the reranker's size and training, not from weight sharing, which makes it cheap: a separate 4B model would double the weights.

\begin{table}[t]
\centering
\small
\setlength{\tabcolsep}{3pt}
\begin{tabular}{lccccc}
\toprule
\textbf{Adapters} & \textbf{R@2} & \textbf{R@5} & \textbf{R@10} & \textbf{All@10} & \textbf{Agent} \\
\midrule
One (\sys{}) & 60.6 & 86.3 & 92.2 & 79.5 & 87.2 \\
Three & 60.2 & 88.4 & 93.7 & 83.3 & 89.8 \\
\midrule
Difference & $-$0.4 & +2.1 & +1.6 & +3.8 & +2.6 \\
\bottomrule
\end{tabular}
\caption{One shared adapter versus three separately trained adapters. The three adapters are trained on the same examples for retrieval, relevance judging, and agent reasoning, respectively. Results are means over two runs on the MuSiQue development set. \emph{Agent} reports recall@10 of the agent's evidence list. Confidence intervals are reported in Appendix~\ref{sec:training}.}
\label{tab:roles}
\end{table}

\paragraph{Sharing one adapter comes with a cost.} Three adapters on the same base, trained separately for retrieval, relevance judging and the agent, achieve higher recall: by 2.6 points in the agent's list ([1.5, 3.7]) and 1.6 in the final list ([0.7, 2.4]) on the development set, and by 0.7 in the final list on the test set ([0.1, 1.2]; Table~\ref{tab:roles}). Merged into the weights, they need two copies: 20.9\,GB peak memory against 13.7 for \sys{}, and 7.9 seconds per question against 7.3.

\paragraph{Time and memory.} On one RTX 4090, one question at a time, \sys{} returns the reranked passages of the first search after 0.8 seconds, the agent's evidence list after 3.6 and the final list after 7.3 (Table~\ref{tab:speed}). The bge stack is 1.0 second faster but needs 16\,GB of memory, against 12 for \sys{} and 24 for the Qwen3 stack (Figure~\ref{fig:pareto}). With fewer candidates, \sys{} matches the bge stack's latency at statistically indistinguishable recall@10 (Appendix~\ref{sec:scale}).

\subsection{The resulting system}
\label{sec:results}

\begin{table}[t]
\centering
\small
\setlength{\tabcolsep}{2.5pt}
\begin{tabular}{lccccc}
\toprule
 & \textbf{R@1} & \textbf{R@2} & \textbf{R@5} & \textbf{R@10} & \textbf{All@10} \\
\midrule
Agentic SAG2 & \textbf{38.21} & \textbf{71.99} & \textbf{92.20} & \textbf{95.39} & \textbf{89.1} \\
\quad open 35B agent$^\ddagger$ & -- & -- & -- & 91.62 & 79.8 \\
\sys{} (4B) & \underline{37.57} & \underline{70.72} & \underline{91.20} & \underline{94.85} & \underline{86.8} \\
\midrule
IRCoT, untrained 4B & 33.67 & 47.99 & 61.76 & 78.27 & 52.7 \\
Search-R1 (7B) & 32.99 & 39.63 & 61.12 & 65.03 & 36.4 \\
\bottomrule
\end{tabular}
\caption{Evidence recall on MuSiQue (1{,}000 questions). Only \sys{} is trained on MuSiQue's training split. \sys{}: mean of two runs (intervals in Appendix~\ref{sec:evaldetails}). $^\ddagger$Passages are still scored by the hosted model. Bold: best; underlined: second best.}
\label{tab:main}
\end{table}

How well does a pipeline built this way perform? Table~\ref{tab:main} compares \sys{} with Agentic SAG2, paired with the per-question records its authors released, which reproduce their reported results. Two one-sided tests at the 5\% level establish equivalence at recall@10 for margins of 1.3 points or more, at recall@1 from 1.4 and at recall@5 from 1.9 (Appendix~\ref{sec:evaldetails}). \sys{} is significantly lower at recall@2, by 1.3 points, and at All@10, by 2.3. Over three training seeds, the difference stays within 2 points at recall@1 and @10 but not at recall@5 (Appendix~\ref{sec:training}). Both systems have an advantage: \sys{} was trained on MuSiQue's training split, and SAG2's repository states that these questions served its development and reports its best historical results, against \sys{}'s means of two runs.

With the open Qwen3-Reranker-4B \citep{zhang2025qwen3embedding} in place of the API model, SAG2 without the agent reaches 80.1 recall@10 and 58.1 All@10 (our run of its code).

\begin{table}[t]
\centering
\small
\setlength{\tabcolsep}{3pt}
\begin{tabular}{lcccc}
\toprule
\textbf{R@5} & \textbf{NQ} & \textbf{Hotpot$^\ast$} & \textbf{2Wiki$^\ast$} & \textbf{MuSiQue$^\ast$} \\
\midrule
NV-Embed-v2 & 75.4 & 94.5 & 76.5 & 69.7 \\
HippoRAG 2 & \textbf{78.0} & 96.3 & 90.4 & 74.7 \\
Agentic SAG2 & -- & \textbf{99.3} & \textbf{99.9} & \textbf{92.2} \\
\sys{} (4B) & \underline{77.4} & \underline{99.0} & \textbf{99.9} & \underline{91.2} \\
\bottomrule
\end{tabular}
\caption{Recall@5 on the other sets of the benchmark. HippoRAG 2 and NV-Embed-v2 \citep{lee2025nvembed}, a 7B retriever: as reported by \citet{gutierrez2025hipporag2}. $^\ast$Training split used in training \sys{}.}
\label{tab:others}
\end{table}

Table~\ref{tab:others} covers the benchmark's other sets. On NQ \sys{} is between the strongest dense retriever and HippoRAG 2; on the two multi-hop sets it is within 0.3 points of Agentic SAG2.

\begin{table}[t]
\centering
\small
\setlength{\tabcolsep}{4pt}
\begin{tabular}{lccc}
\toprule
\textbf{FRAMES} & \textbf{R@5} & \textbf{R@10} & \textbf{All@10} \\
\midrule
bge, one search & 64.9 & 73.2 & 44.4 \\
bge stack & \textbf{80.9} & \textbf{86.1} & \textbf{67.4} \\
\sys{} & \underline{80.5} & \underline{85.6} & \underline{65.5} \\
\midrule
\textbf{LegalBench-RAG} & \textbf{R@1} & \textbf{R@8} & \textbf{P@1} \\
\midrule
bge, one search & 6.6 & 28.6 & 8.3 \\
Original paper & 8.5 & 31.9 & \underline{9.2} \\
StrucChunk$^\dagger$ & \textbf{15.5} & \textbf{48.2} & 4.5 \\
\sys{} & \underline{11.7} & \underline{40.0} & \textbf{13.5} \\
\bottomrule
\end{tabular}
\caption{Two sets outside the training data (single runs). FRAMES: recall of gold articles by the top $k$ passages. LegalBench-RAG: character-level recall and precision, mean of four subsets, fixed 500-character chunks. bge, one search: bge-m3 and BM25, reranked by bge-reranker-v2-m3. $^\dagger$\citet{singh2026strucchunk}.}
\label{tab:ood}
\end{table}

\paragraph{Generalization to unseen data.} None of these datasets was used in training (Table~\ref{tab:ood}; Appendix~\ref{sec:oodapp}). On the news questions of MultiHop-RAG, \sys{} reaches 81.2 recall@10. On FRAMES \citep{krishna2025frames}, it finds all gold articles for 21.2 points more questions than a single bge search and is on par with the bge stack, so the gain comes from the multi-round pipeline. On LegalBench-RAG \citep{pipitone2024legalbenchrag}, it outperforms a single bge search and the original configuration but falls short of structure-aware chunking. On 3.7 million passages of company documents \citep{sun2026enterpriseragbench}, with an approximate index, it is within 2.1 points of Agentic SAG2 on every metric, with no significant difference.

Better evidence yields better answers: from \sys{}'s top five passages, an untrained reader reaches 56.1 F1 on MuSiQue, against 34.2 after one search (Appendix~\ref{sec:qa}).

\paragraph{Contribution of individual stages.} Pool ranking adds 2.5 points of recall@10 to the agent's list, and repair and selection another 1.2 (Table~\ref{tab:stages}).

\section{Conclusion}

The stages of an agentic search pipeline do not each need a separate model. Within a search, the agent's query gives the reranker enough information; when passages from all searches are ranked jointly, the search record becomes important. Twelve layers suffice to filter candidates; full depth is needed only to rescore the top 20, for the agent's reasoning and for the stages after the searches. What these stages need is already in the agent: the text it writes and the layers of its own model. \sys{} runs the whole pipeline in one 4B model on one GPU. Replacing its retriever and reranker with separate models does not improve its final ranking, and its recall@10 is within 2 points of a pipeline built on a frontier API model and a decision model.

\section*{Limitations}

\sys{} is trained on English multi-hop questions over Wikipedia and uses a base model from a single model family, Qwen3.5. Although we repeat the stage analysis with Gemma-3 judges, the full pipeline remains untested on other model families and languages. Extending \sys{} to different architectures, model families, and languages is an important direction for future work.

The search state is important for questions that require chaining across multiple hops, but not for comparison questions. The finding that an agent's query provides sufficient information for within-search relevance judgments also depends on the agent maintaining the search state and using it to formulate its queries.

Sharing a single adapter across stages incurs a recall cost (\S\ref{sec:roles}). Our comparison with Agentic SAG2 relies on the search records released by its authors; we do not rerun the API models used in that system. The search agent also sometimes stops one hop too early, which remains the main source of retrieval errors. Finally, at corpus scales of millions of passages, token-level vectors no longer fit in GPU memory and must instead be stored in host memory and accessed through an approximate index (Appendix~\ref{sec:erb}). The model is available at \url{https://huggingface.co/DeepLethe/MAG-4B}.

\bibliography{refs}

\begin{thebibliography}{56}
\providecommand{\natexlab}[1]{#1}

\bibitem[{Asai et~al.(2024)Asai, Wu, Wang, Sil, and
  Hajishirzi}]{asai2024selfrag}
Akari Asai, Zeqiu Wu, Yizhong Wang, Avirup Sil, and Hannaneh Hajishirzi. 2024.
\newblock Self-{RAG}: Learning to retrieve, generate, and critique through
  self-reflection.
\newblock In \emph{International Conference on Learning Representations}.

\bibitem[{{BAAI}(2024{\natexlab{a}})}]{bgelayerwise}
{BAAI}. 2024{\natexlab{a}}.
\newblock
  {BAAI/\allowbreak{}bge-reranker-v2-\allowbreak{}minicpm-\allowbreak{}layerwise}.
\newblock Hugging Face model card,
  \url{https://huggingface.co/BAAI/bge-reranker-v2-minicpm-layerwise}.

\bibitem[{{BAAI}(2024{\natexlab{b}})}]{bgererankerm3}
{BAAI}. 2024{\natexlab{b}}.
\newblock {BAAI/\allowbreak{}bge-reranker-v2-m3}.
\newblock Hugging Face model card,
  \url{https://huggingface.co/BAAI/bge-reranker-v2-m3}.

\bibitem[{Bacellar(2026)}]{bacellar2026bridgerag}
Andre Bacellar. 2026.
\newblock {BridgeRAG}: Training-free bridge-conditioned retrieval for multi-hop
  question answering.
\newblock \emph{arXiv preprint arXiv:2604.03384}.

\bibitem[{Busolin et~al.(2025)Busolin, Lucchese, Nardini, Orlando, Perego,
  Trani, and Veneri}]{busolin2025see}
Francesco Busolin, Claudio Lucchese, Franco~Maria Nardini, Salvatore Orlando,
  Raffaele Perego, Salvatore Trani, and Alberto Veneri. 2025.
\newblock Efficient re-ranking with cross-encoders via early exit.
\newblock In \emph{Proceedings of the 48th International ACM SIGIR Conference
  on Research and Development in Information Retrieval}.

\bibitem[{Chen et~al.(2026{\natexlab{a}})Chen, Zhuang, Yao, Zuccon, and
  Leelanupab}]{chen2026whererelevance}
Haodong Chen, Shengyao Zhuang, Zheng Yao, Guido Zuccon, and Teerapong
  Leelanupab. 2026{\natexlab{a}}.
\newblock Where relevance emerges: A layer-wise study of internal attention for
  zero-shot re-ranking.
\newblock In \emph{Proceedings of the 49th International ACM SIGIR Conference
  on Research and Development in Information Retrieval}.

\bibitem[{Chen et~al.(2024)Chen, Xiao, Zhang, Luo, Lian, and
  Liu}]{chen2024bgem3}
Jianlyu Chen, Shitao Xiao, Peitian Zhang, Kun Luo, Defu Lian, and Zheng Liu.
  2024.
\newblock {M3-Embedding}: Multi-linguality, multi-functionality,
  multi-granularity text embeddings through self-knowledge distillation.
\newblock In \emph{Findings of the Association for Computational Linguistics:
  ACL 2024}.

\bibitem[{Chen et~al.(2026{\natexlab{b}})Chen, Ma, Zhuang, Lin, Asai, and
  Zhong}]{chen2026agentir}
Zijian Chen, Xueguang Ma, Shengyao Zhuang, Jimmy Lin, Akari Asai, and Victor
  Zhong. 2026{\natexlab{b}}.
\newblock {AgentIR}: Reasoning-aware retrieval for deep research agents.
\newblock \emph{arXiv preprint arXiv:2603.04384}.

\bibitem[{Cho et~al.(2025)Cho, Mahata, Irsoy, He, and Bansal}]{cho2025m3docvqa}
Jaemin Cho, Debanjan Mahata, Ozan Irsoy, Yujie He, and Mohit Bansal. 2025.
\newblock {M3DocVQA}: Multi-modal multi-page multi-document understanding.
\newblock In \emph{Proceedings of the IEEE/CVF International Conference on
  Computer Vision (ICCV) Workshops}, pages 6237--6247.

\bibitem[{{Gemma Team}(2025)}]{gemma3}
{Gemma Team}. 2025.
\newblock {Gemma 3} technical report.
\newblock \emph{arXiv preprint arXiv:2503.19786}.

\bibitem[{Guti{\'e}rrez et~al.(2025)Guti{\'e}rrez, Shu, Qi, Zhou, and
  Su}]{gutierrez2025hipporag2}
Bernal~Jim{\'e}nez Guti{\'e}rrez, Yiheng Shu, Weijian Qi, Sizhe Zhou, and
  Yu~Su. 2025.
\newblock From {RAG} to memory: Non-parametric continual learning for large
  language models.
\newblock In \emph{Proceedings of the 42nd International Conference on Machine
  Learning}, volume 267 of \emph{PMLR}, pages 21497--21515.

\bibitem[{Ho et~al.(2020)Ho, Duong~Nguyen, Sugawara, and
  Aizawa}]{ho2020twowiki}
Xanh Ho, Anh-Khoa Duong~Nguyen, Saku Sugawara, and Akiko Aizawa. 2020.
\newblock Constructing a multi-hop {QA} dataset for comprehensive evaluation of
  reasoning steps.
\newblock In \emph{Proceedings of the 28th International Conference on
  Computational Linguistics}, pages 6609--6625.

\bibitem[{Hu et~al.(2022)Hu, Shen, Wallis, Allen-Zhu, Li, Wang, Wang, and
  Chen}]{hu2022lora}
Edward~J. Hu, Yelong Shen, Phillip Wallis, Zeyuan Allen-Zhu, Yuanzhi Li, Shean
  Wang, Lu~Wang, and Weizhu Chen. 2022.
\newblock {LoRA}: Low-rank adaptation of large language models.
\newblock In \emph{International Conference on Learning Representations}.

\bibitem[{Jiang et~al.(2023)Jiang, Sablayrolles, Mensch, Bamford, Chaplot,
  de~las Casas, Bressand, Lengyel, Lample, Saulnier, Lavaud, Lachaux, Stock,
  Le~Scao, Lavril, Wang, Lacroix, and El~Sayed}]{jiang2023mistral}
Albert~Q. Jiang, Alexandre Sablayrolles, Arthur Mensch, Chris Bamford,
  Devendra~Singh Chaplot, Diego de~las Casas, Florian Bressand, Gianna Lengyel,
  Guillaume Lample, Lucile Saulnier, L{\'e}lio~Renard Lavaud, Marie-Anne
  Lachaux, Pierre Stock, Teven Le~Scao, Thibaut Lavril, Thomas Wang,
  Timoth{\'e}e Lacroix, and William El~Sayed. 2023.
\newblock {Mistral 7B}.
\newblock \emph{arXiv preprint arXiv:2310.06825}.

\bibitem[{Jin et~al.(2025)Jin, Zeng, Yue, Yoon, Arik, Wang, Zamani, and
  Han}]{jin2025searchr1}
Bowen Jin, Hansi Zeng, Zhenrui Yue, Jinsung Yoon, Sercan Arik, Dong Wang, Hamed
  Zamani, and Jiawei Han. 2025.
\newblock Search-{R1}: Training {LLM}s to reason and leverage search engines
  with reinforcement learning.
\newblock In \emph{Second Conference on Language Modeling}.

\bibitem[{Khattab et~al.(2021)Khattab, Potts, and Zaharia}]{khattab2021baleen}
Omar Khattab, Christopher Potts, and Matei Zaharia. 2021.
\newblock Baleen: Robust multi-hop reasoning at scale via condensed retrieval.
\newblock In \emph{Advances in Neural Information Processing Systems},
  volume~34, pages 27670--27682.

\bibitem[{Khattab and Zaharia(2020)}]{khattab2020colbert}
Omar Khattab and Matei Zaharia. 2020.
\newblock {ColBERT}: Efficient and effective passage search via contextualized
  late interaction over {BERT}.
\newblock In \emph{Proceedings of the 43rd International ACM SIGIR Conference
  on Research and Development in Information Retrieval}.

\bibitem[{Krishna et~al.(2025)Krishna, Krishna, Mohananey, Schwarcz, Stambler,
  Upadhyay, and Faruqui}]{krishna2025frames}
Satyapriya Krishna, Kalpesh Krishna, Anhad Mohananey, Steven Schwarcz, Adam
  Stambler, Shyam Upadhyay, and Manaal Faruqui. 2025.
\newblock Fact, fetch, and reason: A unified evaluation of retrieval-augmented
  generation.
\newblock In \emph{Proceedings of the 2025 Conference of the Nations of the
  Americas Chapter of the Association for Computational Linguistics: Human
  Language Technologies (Volume 1: Long Papers)}, pages 4745--4759.

\bibitem[{Kwiatkowski et~al.(2019)Kwiatkowski, Palomaki, Redfield, Collins,
  Parikh, Alberti, Epstein, Polosukhin, Devlin, Lee, Toutanova, Jones, Kelcey,
  Chang, Dai, Uszkoreit, Le, and Petrov}]{kwiatkowski2019nq}
Tom Kwiatkowski, Jennimaria Palomaki, Olivia Redfield, Michael Collins, Ankur
  Parikh, Chris Alberti, Danielle Epstein, Illia Polosukhin, Jacob Devlin,
  Kenton Lee, Kristina Toutanova, Llion Jones, Matthew Kelcey, Ming-Wei Chang,
  Andrew~M. Dai, Jakob Uszkoreit, Quoc Le, and Slav Petrov. 2019.
\newblock {Natural Questions}: A benchmark for question answering research.
\newblock \emph{Transactions of the Association for Computational Linguistics},
  7:452--466.

\bibitem[{Kwon et~al.(2023)Kwon, Li, Zhuang, Sheng, Zheng, Yu, Gonzalez, Zhang,
  and Stoica}]{kwon2023vllm}
Woosuk Kwon, Zhuohan Li, Siyuan Zhuang, Ying Sheng, Lianmin Zheng, Cody~Hao Yu,
  Joseph~E. Gonzalez, Hao Zhang, and Ion Stoica. 2023.
\newblock Efficient memory management for large language model serving with
  {PagedAttention}.
\newblock In \emph{Proceedings of the 29th Symposium on Operating Systems
  Principles}.

\bibitem[{Lee et~al.(2025)Lee, Roy, Xu, Raiman, Shoeybi, Catanzaro, and
  Ping}]{lee2025nvembed}
Chankyu Lee, Rajarshi Roy, Mengyao Xu, Jonathan Raiman, Mohammad Shoeybi, Bryan
  Catanzaro, and Wei Ping. 2025.
\newblock {NV-Embed}: Improved techniques for training {LLMs} as generalist
  embedding models.
\newblock In \emph{International Conference on Learning Representations}.

\bibitem[{Lewis et~al.(2020)Lewis, Perez, Piktus, Petroni, Karpukhin, Goyal,
  K{\"u}ttler, Lewis, Yih, Rockt{\"a}schel, Riedel, and Kiela}]{lewis2020rag}
Patrick Lewis, Ethan Perez, Aleksandra Piktus, Fabio Petroni, Vladimir
  Karpukhin, Naman Goyal, Heinrich K{\"u}ttler, Mike Lewis, Wen-tau Yih, Tim
  Rockt{\"a}schel, Sebastian Riedel, and Douwe Kiela. 2020.
\newblock Retrieval-augmented generation for knowledge-intensive {NLP} tasks.
\newblock In \emph{Advances in Neural Information Processing Systems}.

\bibitem[{Li et~al.(2025)Li, Jin, Zhou, Wu, Li, Ye, and Dou}]{li2025retrollm}
Xiaoxi Li, Jiajie Jin, Yujia Zhou, Yongkang Wu, Zhonghua Li, Qi~Ye, and
  Zhicheng Dou. 2025.
\newblock {RetroLLM}: Empowering large language models to retrieve fine-grained
  evidence within generation.
\newblock In \emph{Proceedings of the 63rd Annual Meeting of the Association
  for Computational Linguistics (Volume 1: Long Papers)}, pages 16754--16779.

\bibitem[{Lin et~al.(2025)Lin, Liu, and Liu}]{lin2025lrag}
Jiaen Lin, Jingyu Liu, and Yingbo Liu. 2025.
\newblock Optimizing multi-hop document retrieval through intermediate
  representations.
\newblock In \emph{Findings of the Association for Computational Linguistics:
  ACL 2025}, pages 15798--15809.

\bibitem[{Meng et~al.(2022)Meng, Bau, Andonian, and Belinkov}]{meng2022rome}
Kevin Meng, David Bau, Alex Andonian, and Yonatan Belinkov. 2022.
\newblock Locating and editing factual associations in {GPT}.
\newblock In \emph{Advances in Neural Information Processing Systems}.

\bibitem[{Muennighoff et~al.(2025)Muennighoff, Su, Wang, Yang, Wei, Yu, Singh,
  and Kiela}]{muennighoff2025gritlm}
Niklas Muennighoff, Hongjin Su, Liang Wang, Nan Yang, Furu Wei, Tao Yu,
  Amanpreet Singh, and Douwe Kiela. 2025.
\newblock Generative representational instruction tuning.
\newblock In \emph{International Conference on Learning Representations}.

\bibitem[{Nogueira and Cho(2019)}]{nogueira2019passage}
Rodrigo Nogueira and Kyunghyun Cho. 2019.
\newblock Passage re-ranking with {BERT}.
\newblock \emph{arXiv preprint arXiv:1901.04085}.

\bibitem[{Pipitone and Houir~Alami(2024)}]{pipitone2024legalbenchrag}
Nicholas Pipitone and Ghita Houir~Alami. 2024.
\newblock {LegalBench-RAG}: A benchmark for retrieval-augmented generation in
  the legal domain.
\newblock \emph{arXiv preprint arXiv:2408.10343}.

\bibitem[{{Qwen Team}(2026)}]{qwen35}
{Qwen Team}. 2026.
\newblock {Qwen3.5}: Towards native multimodal agents.
\newblock \url{https://qwen.ai/blog?id=qwen3.5}.

\bibitem[{Robertson and Zaragoza(2009)}]{robertson2009bm25}
Stephen Robertson and Hugo Zaragoza. 2009.
\newblock The probabilistic relevance framework: {BM25} and beyond.
\newblock \emph{Foundations and Trends in Information Retrieval},
  3(4):333--389.

\bibitem[{Santhanam et~al.(2022{\natexlab{a}})Santhanam, Khattab, Potts, and
  Zaharia}]{santhanam2022plaid}
Keshav Santhanam, Omar Khattab, Christopher Potts, and Matei Zaharia.
  2022{\natexlab{a}}.
\newblock {PLAID}: An efficient engine for late interaction retrieval.
\newblock In \emph{Proceedings of the 31st ACM International Conference on
  Information and Knowledge Management}, pages 1747--1756.

\bibitem[{Santhanam et~al.(2022{\natexlab{b}})Santhanam, Khattab, Saad-Falcon,
  Potts, and Zaharia}]{santhanam2022colbertv2}
Keshav Santhanam, Omar Khattab, Jon Saad-Falcon, Christopher Potts, and Matei
  Zaharia. 2022{\natexlab{b}}.
\newblock {C}ol{BERT}v2: Effective and efficient retrieval via lightweight late
  interaction.
\newblock In \emph{Proceedings of the 2022 Conference of the North American
  Chapter of the Association for Computational Linguistics: Human Language
  Technologies}, pages 3715--3734.

\bibitem[{Sharifymoghaddam et~al.(2026)Sharifymoghaddam, Babakhin,
  Esfandiarpoor, Holworthy, Lin, and Liu}]{sharifymoghaddam2026acare}
Sahel Sharifymoghaddam, Yauhen Babakhin, Reza Esfandiarpoor, Oliver Holworthy,
  Jimmy Lin, and Bo~Liu. 2026.
\newblock {ACARE}: Agent-context-aware reranker for iterative search.
\newblock \emph{arXiv preprint arXiv:2610.35840}.

\bibitem[{Shi et~al.(2026)Shi, Wang, Shan, Peng, Lin, and Jin}]{shi2026urag}
Yongxin Shi, Jiapeng Wang, Zeyu Shan, Dezhi Peng, Zening Lin, and Lianwen Jin.
  2026.
\newblock {URaG}: Unified retrieval and generation in multimodal {LLMs} for
  efficient long document understanding.
\newblock In \emph{Proceedings of the AAAI Conference on Artificial
  Intelligence}.

\bibitem[{Shin et~al.(2026)Shin, Shim, Park, Seo, and Lim}]{shin2026hikey}
Joongmin Shin, Gyuho Shim, Jeongbae Park, Jaehyung Seo, and Heuiseok Lim. 2026.
\newblock {H}i{KEY}: Hierarchical multimodal retrieval for open-domain document
  question answering.
\newblock In \emph{Proceedings of the 64th Annual Meeting of the Association
  for Computational Linguistics (Volume 1: Long Papers)}, pages 17967--17987.

\bibitem[{Singh et~al.(2026)Singh, Tripathi, and Singh}]{singh2026strucchunk}
Surya~Deep Singh, Ashutosh Tripathi, and Gaurav~Deep Singh. 2026.
\newblock {StrucChunk}: Structure-aware retrieval for legal document {RAG}.
\newblock \emph{arXiv preprint arXiv:2610.26313}.

\bibitem[{Soldaini and Moschitti(2020)}]{soldaini2020cascade}
Luca Soldaini and Alessandro Moschitti. 2020.
\newblock The {Cascade Transformer}: An application for efficient answer
  sentence selection.
\newblock In \emph{Proceedings of the 58th Annual Meeting of the Association
  for Computational Linguistics}, pages 5697--5708.

\bibitem[{Song et~al.(2025)Song, Jiang, Min, Chen, Chen, Zhao, Fang, and
  Wen}]{song2025r1searcher}
Huatong Song, Jinhao Jiang, Yingqian Min, Jie Chen, Zhipeng Chen, Wayne~Xin
  Zhao, Lei Fang, and Ji-Rong Wen. 2025.
\newblock {R1-Searcher}: Incentivizing the search capability in {LLMs} via
  reinforcement learning.
\newblock \emph{arXiv preprint arXiv:2503.05592}.

\bibitem[{Sun et~al.(2023)Sun, Yan, Ma, Wang, Ren, Chen, Yin, and
  Ren}]{sun2023rankgpt}
Weiwei Sun, Lingyong Yan, Xinyu Ma, Shuaiqiang Wang, Pengjie Ren, Zhumin Chen,
  Dawei Yin, and Zhaochun Ren. 2023.
\newblock Is {ChatGPT} good at search? {Investigating} large language models as
  re-ranking agents.
\newblock In \emph{Proceedings of the 2023 Conference on Empirical Methods in
  Natural Language Processing}.

\bibitem[{Sun et~al.(2026)Sun, Rahmfeld, Weaver, Chen, Desai, Huang, and
  Butler}]{sun2026enterpriseragbench}
Yuhong Sun, Joachim Rahmfeld, Chris Weaver, Weijia Chen, Roshan Desai, Wenxi
  Huang, and Mark~H. Butler. 2026.
\newblock {EnterpriseRAG-Bench}: A {RAG} benchmark for company internal
  knowledge.
\newblock \emph{arXiv preprint arXiv:2605.05253}.

\bibitem[{Tang et~al.(2024)Tang, Chen, Li, Yu, Lu, Fu, Yu, Lin, Huang, He, Han,
  Sun, and Li}]{tang2024selfretrieval}
Qiaoyu Tang, Jiawei Chen, Zhuoqun Li, Bowen Yu, Yaojie Lu, Cheng Fu, Haiyang
  Yu, Hongyu Lin, Fei Huang, Ben He, Xianpei Han, Le~Sun, and Yongbin Li. 2024.
\newblock {Self-Retrieval}: End-to-end information retrieval with one large
  language model.
\newblock In \emph{Advances in Neural Information Processing Systems},
  volume~37.

\bibitem[{Tang and Yang(2024)}]{tang2024multihoprag}
Yixuan Tang and Yi~Yang. 2024.
\newblock {MultiHop-RAG}: Benchmarking retrieval-augmented generation for
  multi-hop queries.
\newblock In \emph{First Conference on Language Modeling}.

\bibitem[{Tran et~al.(2026)Tran, Li, Florian, Patterson, Milanova, and
  Sun}]{tran2025corer}
Linh Tran, Yulong Li, Radu Florian, Stacy Patterson, Ana Milanova, and Wei Sun.
  2026.
\newblock Contrastive retrieval heads for improved attention-based reranking.
\newblock In \emph{Advances in Neural Information Processing Systems}.

\bibitem[{Trivedi et~al.(2022)Trivedi, Balasubramanian, Khot, and
  Sabharwal}]{trivedi2022musique}
Harsh Trivedi, Niranjan Balasubramanian, Tushar Khot, and Ashish Sabharwal.
  2022.
\newblock {MuSiQue}: Multihop questions via single-hop question composition.
\newblock \emph{Transactions of the Association for Computational Linguistics},
  10:539--554.

\bibitem[{Trivedi et~al.(2023)Trivedi, Balasubramanian, Khot, and
  Sabharwal}]{trivedi2023ircot}
Harsh Trivedi, Niranjan Balasubramanian, Tushar Khot, and Ashish Sabharwal.
  2023.
\newblock Interleaving retrieval with chain-of-thought reasoning for
  knowledge-intensive multi-step questions.
\newblock In \emph{Proceedings of the 61st Annual Meeting of the Association
  for Computational Linguistics}.

\bibitem[{Wang et~al.(2025)Wang, Chen, Yang, Huang, Dou, and
  Wei}]{wang2025corag}
Liang Wang, Haonan Chen, Nan Yang, Xiaolong Huang, Zhicheng Dou, and Furu Wei.
  2025.
\newblock Chain-of-retrieval augmented generation.
\newblock In \emph{Advances in Neural Information Processing Systems}.

\bibitem[{Wu et~al.(2026)Wu, Liang, and Li}]{sag2}
Yuchao Wu, XingCheng Liang, and Guanxian Li. 2026.
\newblock {SAG2}: Embedding-free multi-hop retrieval with {BM25} and decision
  models.
\newblock \emph{arXiv preprint arXiv:2610.22588}.
\newblock Recall@1/2/5 from \url{https://github.com/Zleap-AI/SAG-Benchmark}.

\bibitem[{Xin et~al.(2020{\natexlab{a}})Xin, Nogueira, Yu, and
  Lin}]{xin2020earlyranking}
Ji~Xin, Rodrigo Nogueira, Yaoliang Yu, and Jimmy Lin. 2020{\natexlab{a}}.
\newblock Early exiting {BERT} for efficient document ranking.
\newblock In \emph{Proceedings of SustaiNLP: Workshop on Simple and Efficient
  Natural Language Processing}, pages 83--88.

\bibitem[{Xin et~al.(2020{\natexlab{b}})Xin, Tang, Lee, Yu, and
  Lin}]{xin2020deebert}
Ji~Xin, Raphael Tang, Jaejun Lee, Yaoliang Yu, and Jimmy Lin.
  2020{\natexlab{b}}.
\newblock {DeeBERT}: Dynamic early exiting for accelerating {BERT} inference.
\newblock In \emph{Proceedings of the 58th Annual Meeting of the Association
  for Computational Linguistics}.

\bibitem[{Xiong et~al.(2021)Xiong, Li, Iyer, Du, Lewis, Wang, Mehdad, Yih,
  Riedel, Kiela, and O{\u{g}}uz}]{xiong2021mdr}
Wenhan Xiong, Xiang~Lorraine Li, Srini Iyer, Jingfei Du, Patrick Lewis,
  William~Yang Wang, Yashar Mehdad, Wen-tau Yih, Sebastian Riedel, Douwe Kiela,
  and Barlas O{\u{g}}uz. 2021.
\newblock Answering complex open-domain questions with multi-hop dense
  retrieval.
\newblock In \emph{International Conference on Learning Representations}.

\bibitem[{Yang et~al.(2018)Yang, Qi, Zhang, Bengio, Cohen, Salakhutdinov, and
  Manning}]{yang2018hotpotqa}
Zhilin Yang, Peng Qi, Saizheng Zhang, Yoshua Bengio, William Cohen, Ruslan
  Salakhutdinov, and Christopher~D. Manning. 2018.
\newblock {H}otpot{QA}: A dataset for diverse, explainable multi-hop question
  answering.
\newblock In \emph{Proceedings of the 2018 Conference on Empirical Methods in
  Natural Language Processing}, pages 2369--2380.

\bibitem[{Yoon et~al.(2026)Yoon, Choi, and Han}]{yoon2026bridge}
Jeewoo Yoon, Seong Choi, and Jinyoung Han. 2026.
\newblock Reranking misses the bridge: Diagnosing multi-hop {RAG} failures with
  grounded-bridge reranking.
\newblock \emph{arXiv preprint arXiv:2612.06892}.
\newblock Accepted at AAAI 2027.

\bibitem[{Yu et~al.(2024)Yu, Ping, Liu, Wang, You, Zhang, Shoeybi, and
  Catanzaro}]{yu2024rankrag}
Yue Yu, Wei Ping, Zihan Liu, Boxin Wang, Jiaxuan You, Chao Zhang, Mohammad
  Shoeybi, and Bryan Catanzaro. 2024.
\newblock {RankRAG}: Unifying context ranking with retrieval-augmented
  generation in {LLM}s.
\newblock In \emph{Advances in Neural Information Processing Systems}.

\bibitem[{Zhang et~al.(2024{\natexlab{a}})Zhang, Zhang, Zhang, Liu, and
  Huang}]{zhang2024beam}
Jiahao Zhang, Haiyang Zhang, Dongmei Zhang, Yong Liu, and Shen Huang.
  2024{\natexlab{a}}.
\newblock End-to-end beam retrieval for multi-hop question answering.
\newblock In \emph{Proceedings of the 2024 Conference of the North American
  Chapter of the Association for Computational Linguistics: Human Language
  Technologies (Volume 1: Long Papers)}, pages 1718--1731.

\bibitem[{Zhang et~al.(2024{\natexlab{b}})Zhang, Peng, Sun, Chen, Liang, Zhang,
  Zhou, Chen, and Zhang}]{zhang2024onegen}
Jintian Zhang, Cheng Peng, Mengshu Sun, Xiang Chen, Lei Liang, Zhiqiang Zhang,
  Jun Zhou, Huajun Chen, and Ningyu Zhang. 2024{\natexlab{b}}.
\newblock {O}ne{G}en: Efficient one-pass unified generation and retrieval for
  {LLM}s.
\newblock In \emph{Findings of the Association for Computational Linguistics:
  EMNLP 2024}, pages 4088--4119.

\bibitem[{Zhang et~al.(2025)Zhang, Li, Long, Zhang, Lin, Yang, Xie, Yang, Liu,
  Lin, Huang, and Zhou}]{zhang2025qwen3embedding}
Yanzhao Zhang, Mingxin Li, Dingkun Long, Xin Zhang, Huan Lin, Baosong Yang,
  Pengjun Xie, An~Yang, Dayiheng Liu, Junyang Lin, Fei Huang, and Jingren Zhou.
  2025.
\newblock {Qwen3 Embedding}: Advancing text embedding and reranking through
  foundation models.
\newblock \emph{arXiv preprint arXiv:2506.05176}.

\end{thebibliography}

\appendix
\renewcommand{\topfraction}{0.9}\renewcommand{\dbltopfraction}{0.9}\setcounter{dbltopnumber}{2}\setcounter{topnumber}{3}\renewcommand{\textfraction}{0.05}\renewcommand{\floatpagefraction}{0.8}\renewcommand{\dblfloatpagefraction}{0.8}
\let\FloatBarrier\relax %

\section{Serving and training}
\label{sec:app-serving}\label{sec:scale}\label{sec:training}

\begin{table}[!htbp]
\centering
\small
\begin{tabular}{lcc}
\toprule
\textbf{Available to the caller} & \textbf{Mean} & \textbf{Median} \\
\midrule
Passages of the first search & 0.82 & 0.81 \\
Agent's evidence list & 3.56 & 3.41 \\
List after pool ranking & 5.37 & 5.28 \\
Final list & 7.28 & 7.17 \\
\bottomrule
\end{tabular}
\caption{Seconds from the question to each streamed result on one RTX 4090, one question at a time (100 MuSiQue development questions). All roles run in one vLLM engine holding one copy of the weights, limited to 48\% of the card; whole-card peak memory was 13.7\,GB.}
\label{tab:speed}
\end{table}

\begin{table}[!htbp]
\centering
\small
\setlength{\tabcolsep}{3pt}
\begin{tabular}{lccc}
\toprule
 & \textbf{Weights} & \textbf{Peak mem.} & \textbf{Final} \\
\midrule
\sys{}, one engine & 4.8\,GiB & 13.7\,GB & 7.3\,s \\
bge stack & 6.9\,GiB & 17.2\,GB & 6.3\,s \\
\quad encoders in vLLM & 6.9\,GiB & 16.5\,GB & 6.1\,s \\
\bottomrule
\end{tabular}
\caption{The same pipeline with bge-m3 retrieval and bge-reranker in \sys{}'s agent (``bge stack''), measured back to back on an idle RTX 4090 as in Table~\ref{tab:speed} (100 development questions).
Recall@10 on the 1{,}000 test questions, both systems in the same serial pipeline, one run each: agent's list \sys{} 90.9, stack 84.4; final list 94.7 and 94.7.}
\label{tab:stack}
\end{table}

\begin{figure}[!htbp]
\centering
\includegraphics[width=0.92\columnwidth]{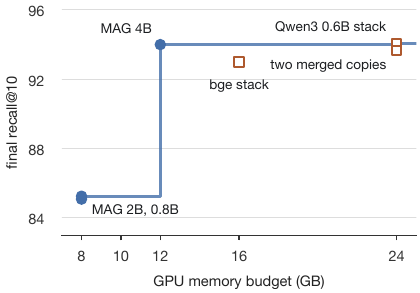}
\caption{Final recall@10 on the 100 timed development questions against the smallest GPU memory budget at which each system runs. The line is the best recall available at each budget.}
\label{fig:pareto}
\end{figure}

\paragraph{Smaller cards.} We emulate cards of 8, 10, 12, 16 and 24\,GB on one RTX 4090 by lowering vLLM's memory share so that the whole pipeline (engines, encoders, rerankers and index) fits the budget, with the deployed settings otherwise unchanged. A system counts as fitting if it starts, answers all 100 timed development questions and its measured peak stays within the budget. \sys{} 4B fits from 12\,GB, its 2B and 0.8B versions from 8\,GB, the bge stack from 16\,GB, and the 0.6B Qwen3 stack and two merged copies only at 24\,GB (the Qwen3 stack exceeds 16\,GB while it encodes the corpus at startup). Below these budgets vLLM cannot reserve the cache for one 32k-token sequence. Wherever a system fits, its recall equals its recall at 24\,GB (Figure~\ref{fig:pareto}). We do not compare times here: other jobs loaded the host's processors during these runs.

\paragraph{A faster setting.} With 40 candidates at the exit and 10 at full depth instead of 100 and 20, the search tool spends less time in layers 1--12. Because the host's load varied, we timed this setting and the bge stack each alongside the default \sys{} on another GPU and compare their times relative to it: 0.85 for this setting and 0.83 for the bge stack. On the test questions, its final recall@10 is 94.2 against 94.7 for the bge stack ($-$0.46 [$-$1.05, 0.19]) and 94.9 for the default setting.

\paragraph{Serving.} With concurrent requests on one RTX 4090 the server answers 8.2, 12.0, 12.6 and 12.2 questions per minute at concurrency 1, 4, 8 and 16. On a 115k-passage Wikipedia corpus, ten times the MuSiQue corpus, the index takes 3.6\,GB and the full pipeline peaks at 16.5\,GB.

\begin{table}[!htbp]
\centering
\small
\begin{tabular}{lrr}
\toprule
\textbf{Kind of example} & \textbf{Pool} & \textbf{Steps$\times$batch} \\
\midrule
Relevance, full depth and exit & 84{,}800 & 200$\times$32 \\
Relevance, exit only & 75{,}200 & 400$\times$32 \\
First-stage retrieval queries & 33{,}423 & 400$\times$32 \\
Selection states & 9{,}978 & 50$\times$8 \\
Repair examples & 23{,}375 & 50$\times$8 \\
Search trajectories & 2{,}166 & 100$\times$4 \\
\bottomrule
\end{tabular}
\caption{The final joint training stage: 1{,}200 steps that cycle through the six kinds of example (24 steps per cycle).}
\label{tab:training}
\end{table}

\paragraph{Training.} The adapter is a LoRA of rank 64 ($\alpha = 64$, no dropout) on the query, key, value and output projections of the eight full-attention layers and on the three feed-forward projections of all 32 layers; it has 84.9M trainable parameters, 1.8\% of the model. Training starts from a fresh adapter and has three stages, each run to a fixed step with no checkpoint selection: 4{,}000 steps on relevance pairs, selection states, repair examples and search trajectories; 1{,}200 steps that add the current trajectory set; and the joint stage of Table~\ref{tab:training}. The trajectories were produced on training questions by an earlier agent of ours and kept only when they recovered every gold passage.

\paragraph{First-stage retrieval.} The retrieval queries are the single-hop sub-questions of MuSiQue training questions paired with that hop's gold passage, and the original questions paired with any gold passage. Each query has one positive and seven hard negatives mined with BM25, and the loss is cross-entropy over MaxSim scores. Without a projection head, this loss moves the states of layers 1--4 that every other role also reads. We therefore add an anchor on retrieval steps: the mean squared distance of the layer-1--4 output states from those of the frozen starting adapter, relative to their energy, with weight 10. A variant with a 2.8M-parameter projection head reaches 92.60 recall@10 end to end on the development set against 92.18 (+0.42 [$-$0.46, 1.28]). Trained at layer 8 instead of 4, the read-out retrieves somewhat better (+1.02 end to end [0.06, 1.99], one run); we keep layer 4, where indexing a corpus costs half the layers.

\paragraph{Data.} The relevance pairs come from MuSiQue (80{,}362), 2WikiMultihopQA (64{,}578) and HotpotQA (15{,}060) training questions; the selection states and repair examples from MuSiQue and 2WikiMultihopQA; the trajectories from all three; the retrieval queries from MuSiQue. No question of any evaluation set or of the development set appears in training. Of the gold passages of the evaluation sets, 0.4\% (NQ) to 7.4\% (2WikiMultihopQA) were a positive example in training, and questions whose gold passages never appear in training are recalled at least as well as the others (96.7 against 92.8 recall@10 on MuSiQue).

\paragraph{Training seeds.} Repeating the final stage with two other seeds gives 94.18 and 94.81 recall@10 on the test questions, against 94.85 for the released model, the first one trained. Averaged per question over the three seeds, the difference to Agentic SAG2 is $-$0.44 at recall@1 (90\% interval [$-$1.06, 0.12]), $-$1.72 at recall@5 ([$-$2.53, $-$0.85]) and $-$0.78 at recall@10 ([$-$1.42, $-$0.13]).

\paragraph{Separate adapters.} The three adapters of Table~\ref{tab:roles} are trained for retrieval, for relevance and the exit, and for the agent, selection and repair, on the same steps and schedule. The paired 95\% intervals of the differences are [$-$1.32, 0.49] at recall@2, [1.00, 3.25] at recall@5, [0.68, 2.42] at recall@10, [1.59, 6.02] at All@10 and [1.50, 3.69] in the agent's list. Merged, the adapters need two full copies of the network, 9.3 instead of 4.65\,GiB in fp8; on one card these take 7.90\,s per question and peak at 20.9\,GB. Unmerged, as three LoRA adapters on one base in one engine, they take 41\% longer per question (10.2 against 7.3\,s).

\section{Evaluation details}
\label{sec:evaldetails}

\paragraph{Data.} The 1{,}000 MuSiQue test questions are 518 two-hop, 316 three-hop and 166 four-hop. The development set has all 238 four-hop questions and samples of the three- and two-hop ones from MuSiQue's development split, with an 11{,}656-passage corpus built the same way; no question is shared with the test questions. NQ, HotpotQA and 2WikiMultihopQA have 1{,}000 questions each with their own corpora \citep{gutierrez2025hipporag2}. For MultiHop-RAG we cut its 609 articles into 9{,}529 passages of about 130 words and take as gold the passages that contain each evidence sentence (2{,}255 queries, 2.7 gold passages each).

\paragraph{Runs.} Accuracy results use the deployed model, with the generation and judgment roles in fp8 under vLLM. Tables state whether a number is a single run or a mean of two; repeated runs repeat inference with one trained model. In Table~\ref{tab:main}, \sys{} is the mean of two runs (recall@10 94.82 and 94.88), with 95\% intervals over questions of $\pm$0.9--2.0 points (recall@10 [94.0, 95.7], All@10 [84.8, 88.8]). Differences and intervals are computed from unrounded per-question values.

\paragraph{Baselines.} Agentic SAG2 calls its BM25-based index up to three times. Its recall@10 and All@10 (there AE@10) come from the paper, its recall@1, @2 and @5 from the public benchmark repository. IRCoT is prompted with three MuSiQue training questions; Search-R1 was trained with reinforcement learning on NQ and HotpotQA.

\paragraph{Equivalence with Agentic SAG2.} \sys{} minus Agentic SAG2 on MuSiQue, with the 90\% bootstrap intervals of the two one-sided tests: $-$0.63 at recall@1 ([$-$1.33, 0.03]), $-$1.00 at recall@5 ([$-$1.90, $-$0.07]) and $-$0.55 at recall@10 ([$-$1.28, 0.19]), so the smallest margins at which the tests pass are 1.4, 1.9 and 1.3 points. The differences at recall@2 ($-$1.3, 95\% interval [$-$2.4, $-$0.1]) and All@10 ($-$2.3 [$-$4.3, $-$0.4]) are significant.

\section{Further results}
\label{sec:app-results}\label{sec:hopsapp}\label{sec:openapp}

\begin{table}[!htbp]
\centering
\small
\setlength{\tabcolsep}{4pt}
\begin{tabular}{lccccc}
\toprule
\textbf{List after} & \textbf{R@1} & \textbf{R@2} & \textbf{R@5} & \textbf{R@10} & \textbf{All@10} \\
\midrule
Search agent & 36.60 & 68.92 & 87.14 & 91.21 & 78.5 \\
+ pool ranking & 37.18 & 69.78 & 89.14 & 93.68 & 83.9 \\
+ repair, select & 37.57 & 70.72 & 91.20 & 94.85 & 86.8 \\
\bottomrule
\end{tabular}
\caption{Recall of the streamed lists on MuSiQue, in the order in which a caller receives them.}
\label{tab:stages}
\end{table}

Table~\ref{tab:stages} gives the recall of the lists that a caller receives in turn.

\subsection{Other search tools}
\label{sec:app-stages}\label{sec:fsapp}\label{sec:baselines}

\begin{table}[!t]
\centering
\small
\setlength{\tabcolsep}{2.7pt}
\begin{tabular}{lcccccc}
\toprule
\textbf{Search tool} & \textbf{R@1} & \textbf{R@2} & \textbf{R@5} & \textbf{R@10} & \textbf{All@10} & \textbf{Agent} \\
\midrule
\sys{} & 37.7 & 71.2 & 90.8 & 94.7 & 86.4 & 90.9 \\
bge stack & 37.9 & 71.0 & 91.2 & 94.7 & 85.9 & 84.4 \\
Qwen3 0.6B & 37.7 & 71.3 & 91.0 & 94.9 & 87.0 & 88.4 \\
\bottomrule
\end{tabular}
\caption{\sys{}'s pipeline with its own first two stages or with an off-the-shelf search tool (bge-m3 and bge-reranker-v2-m3, or Qwen3-Embedding-0.6B and Qwen3-Reranker-0.6B); the agent and final stages are \sys{}'s in all rows. Recall of the final list and recall@10 of the agent's list (Agent); 1{,}000 MuSiQue test questions, all three in the same serial pipeline, one run each.}
\label{tab:qwenstack}
\end{table}

\begin{table}[!t]
\centering
\small
\setlength{\tabcolsep}{3pt}
\begin{tabular}{lcc}
\toprule
 & \textbf{One search} & \textbf{Full pipeline} \\
 & \textbf{(official)} & \textbf{(dev)} \\
\midrule
BM25 & 51.1 & 91.7 \\
ColBERTv2 & 59.2 & -- \\
bge-m3 & 62.2 & -- \\
bge-m3 + 0.3 BM25 & 64.4 & 92.7 \\
\sys{} layer 4 + 0.3 BM25 & 56.5 & 92.2 \\
\midrule
\multicolumn{3}{l}{\emph{reranking the top 100 of the line above}} \\
bge-reranker-v2-m3 & 68.3 & -- \\
\sys{} layer-12 exit & 65.3 & -- \\
\sys{} exit $\to$ full on 20 & 69.7 & -- \\
\sys{} full on all 100 & 70.6 & -- \\
\bottomrule
\end{tabular}
\caption{Recall@10 on MuSiQue with off-the-shelf first stages and rerankers. ``One search'' answers each of the 1{,}000 questions with a single search on the question; ``full pipeline'' runs \sys{} on the 598 development questions with only its first stage replaced (mean of two runs).}
\label{tab:firststage}
\end{table}

Table~\ref{tab:firststage} replaces the first stage or the reranker of \sys{} with off-the-shelf models on MuSiQue, among them ColBERTv2 \citep{santhanam2022colbertv2}, and Table~\ref{tab:qwenstack} replaces both inside the full pipeline, on the 1{,}000 test questions. Against \sys{}, the agent's list of the Qwen3 stack is 2.43 points lower in recall@10 ([$-$3.57, $-$1.21]) and that of the bge stack 6.48 lower ([$-$7.98, $-$4.95]); their final lists are level (+0.25 [$-$0.33, 0.84] and $-$0.03 [$-$0.62, 0.64]). bge-reranker fine-tuned on \sys{}'s relevance pairs gives an agent's list 3.71 points below \sys{}'s own reranker ([$-$5.62, $-$1.74]).

\subsection{Outside the training data}
\label{sec:app-ood}\label{sec:oodapp}\label{sec:erb}\label{sec:m3d}

\paragraph{FRAMES and LegalBench-RAG.} The FRAMES corpus is the 2{,}515 Wikipedia articles linked by the questions (138k passages). Against one bge search, \sys{} gains 12.4 points of recall@10 on FRAMES ([10.6, 14.3]) and 21.2 of All@10 ([17.4, 24.8]); on LegalBench-RAG it gains 11.4 points of recall@8 ([8.9, 13.7]) and 5.2 of precision@1 ([3.2, 7.1]). The bge stack is level with \sys{} on FRAMES (recall@10 +0.5 [$-$0.4, 1.4]).

\paragraph{A collection of 3.7 million passages.} EnterpriseRAG-Bench \citep{sun2026enterpriseragbench} holds 511{,}962 documents of a simulated company; we use the 470 questions with gold documents, as Agentic SAG2 does, and cut the documents into 3{,}713{,}136 passages (674M tokens). Exact MaxSim over this many token vectors is too slow, so the vectors are stored in int8 (86\,GB, in host memory) behind an inverted file in the manner of PLAID \citep{santhanam2022plaid}; a search scores about 2{,}700 candidate passages exactly. With this first stage, \sys{} is not significantly different from Agentic SAG2 on any measure (Table~\ref{tab:erb}): the paired differences are $-$2.1 at recall@5, $-$1.5 at AE@5, $-$0.2 at recall@10 and $-$0.2 at AE@10. A question takes 20.3\,s, and peak GPU memory is 19.4\,GB.

\begin{table}[!htbp]
\centering
\small
\setlength{\tabcolsep}{3pt}
\begin{tabular}{lcccc}
\toprule
 & \textbf{R@5} & \textbf{AE@5} & \textbf{R@10} & \textbf{AE@10} \\
\midrule
BM25 & 58.4 & 52.3 & 65.0 & 59.6 \\
Agentic SAG2 & \textbf{77.7} & \textbf{71.9} & \textbf{81.1} & \textbf{76.6} \\
\sys{}, BM25 first stage & \underline{76.5} & \underline{70.6} & 79.0 & 73.6 \\
\sys{}, hybrid via index & 75.6 & 70.4 & \underline{80.9} & \underline{76.4} \\
\bottomrule
\end{tabular}
\caption{EnterpriseRAG-Bench, 470 questions over 3.7M passages: document-level recall and AE (all gold documents among the first $k$), single runs.}
\label{tab:erb}
\end{table}

\paragraph{PDF pages.} M3DocVQA \citep{cho2025m3docvqa} asks 2{,}441 questions over 3{,}255 Wikipedia pages saved as PDF documents (41{,}018 PDF pages). We render each page and transcribe it once with a page-reading adapter of the same base model, used as an OCR step and not part of \sys{}'s weights; each page becomes one passage. We follow the document-level metrics of HiKEY \citep{shin2026hikey}.

\begin{table}[!htbp]
\centering
\small
\begin{tabular}{lcccc}
\toprule
 & \textbf{Recall} & \textbf{MRR} & \textbf{Hit} & \textbf{All} \\
\midrule
HiKEY & \underline{84.9} & \textbf{91.8} & \textbf{96.1} & 73.6 \\
\sys{}, cited only & 84.1 & 89.0 & 94.4 & \underline{74.0} \\
\sys{}, filled to ten & \textbf{87.0} & \underline{89.4} & \underline{95.5} & \textbf{78.6} \\
\bottomrule
\end{tabular}
\caption{Document retrieval on M3DocVQA (single run). HiKEY numbers as reported by its authors. Both use the benchmark's page list; we rendered the PDFs ourselves from the listed Wikipedia pages, so page images can differ from HiKEY's.}
\end{table}

\subsection{Answers and smaller models}
\label{sec:qa}\label{sec:size}

\begin{table}[!htbp]
\centering
\small
\setlength{\tabcolsep}{3pt}
\begin{tabular}{lccccc}
\toprule
\textbf{F1@5} & \textbf{MuSiQue} & \textbf{Hotpot} & \textbf{2Wiki} & \textbf{NQ} & \textbf{MH} \\
\midrule
No evidence & 10.0 & 23.7 & 30.3 & 26.5 & 57.4 \\
BM25 & 21.7 & 53.8 & 41.9 & 53.5 & 71.1 \\
bge, one search & 33.8 & 68.2 & 47.7 & 58.8 & 74.2 \\
bge stack & \textbf{57.1} & \underline{76.3} & \underline{67.0} & \underline{59.5} & \underline{81.3} \\
\sys{}, one search & 34.2 & 68.1 & 48.4 & 59.2 & 74.9 \\
\sys{}, final & \underline{56.1} & \textbf{77.0} & \textbf{67.3} & \textbf{59.8} & \textbf{81.6} \\
\midrule
Gold & 67.9 & 79.9 & 70.7 & 67.3 & 81.5 \\
\bottomrule
\end{tabular}
\caption{Token F1 of a fixed reader (the base Qwen3.5-4B, no adapter, greedy decoding, one run) that answers from the top five passages of each system. ``bge, one search'': bge-m3 retrieval reranked by bge-reranker-v2-m3; ``bge stack'': the same tool inside \sys{}'s pipeline; ``one search'': the first reranked search of \sys{}; MH: MultiHop-RAG.}
\label{tab:qa}
\end{table}

\paragraph{Answers from the evidence.} A fixed reader that we did not train, the base Qwen3.5-4B, answers each question from the top five passages of each system (Table~\ref{tab:qa}). On the multi-hop sets the final list of \sys{} lifts F1 by 7 to 22 points over the strongest single-search pipeline and comes within 12 points of the reader with gold passages. With Qwen3.5-27B and DeepSeek-V4.1-Flash as readers, the gap to one bge search is 26--28 points on MuSiQue.

\begin{table}[!htbp]
\centering
\small
\setlength{\tabcolsep}{2.6pt}
\begin{tabular}{lcccccc}
\toprule
\textbf{Base} & \textbf{R@5} & \textbf{R@10} & \textbf{All@10} & \textbf{Agent} & \textbf{Dev} & \textbf{Final s} \\
\midrule
0.8B & 81.4 & 86.7 & 72.5 & 72.9 & 82.7 & 5.5 \\
2B & 85.7 & 90.8 & 78.1 & 84.7 & 86.2 & 5.5 \\
4B (\sys{}) & 91.2 & 94.8 & 86.8 & 91.2 & 92.2 & 7.3 \\
\bottomrule
\end{tabular}
\caption{\sys{} trained on smaller bases (single runs; 4B is the final model, mean of the two runs reported elsewhere). R@5, R@10 and All@10 of the final list and R@10 of the agent's list on the 1{,}000 MuSiQue test questions; Dev: final R@10 on the 598 development questions. Seconds to the final list on 100 development questions, measured back to back on one idle RTX 4090 as in Table~\ref{tab:speed}; peak memory is 13.5--13.7\,GB, set by the fixed vLLM budget.}
\label{tab:size}
\end{table}

\paragraph{Smaller base models.} We trained \sys{} on the 0.8B and 2B bases of Qwen3.5 with the same data, steps and hyperparameters; both have 24 layers, with the exit at layer 8 (Table~\ref{tab:size}). They finish only 1.8\,s earlier than the 4B model, since the time is dominated by the agent's turns, and recall falls by about four points per halving of the base. Most of the loss is in the search agent (agent's list 84.7 and 72.9 against 91.2).

\section{The reranker inside the search}
\label{sec:app-search}\label{sec:rquery}\label{sec:ttest}\label{sec:xfam}

\paragraph{Judges.} The judges of Figure~\ref{fig:stage}a are the final model cut to its first $k$ layers, each trained alone with a LoRA adapter of rank 64, binary cross-entropy and 1{,}500 steps of 32 pairs. Only the input changes: the state judge reads the question and the relation chain, the Q+q judge the question and the current query in place of the chain, and the question-only judge neither. Each training pair of the Q+q judge carries the query of the search that retrieved it: we regenerated the candidates of the 38{,}626 searches in the agent's logs on 13{,}451 training questions, which gives 157{,}995 pairs.

\begin{table}[!t]
\centering
\renewcommand{\arraystretch}{0.92}
\footnotesize
\setlength{\tabcolsep}{2pt}
\resizebox{\columnwidth}{!}{\begin{tabular}{llccccccc}
\toprule
 & & \multicolumn{3}{c}{\textbf{Development (598)}} & \multicolumn{3}{c}{\textbf{Test (1{,}000)}} & \\
\cmidrule(lr){3-5}\cmidrule(lr){6-8}
\textbf{Depth} & \textbf{Judge reads} & \textbf{Agent} & \textbf{R@10} & \textbf{All@10} & \textbf{Agent} & \textbf{R@10} & \textbf{All@10} & \textbf{ms} \\
\midrule
4 & Question & 50.78 & 89.03 & 71.66 & 57.52 & 92.85 & 81.10 & 242 \\
 & Q+q, aligned & 68.92 & 90.84 & 76.00 & 76.27 & 93.69 & 84.50 & 235 \\
 & State & 65.29 & 89.98 & 75.17 & 71.93 & 93.47 & 83.90 & 233 \\
\midrule
8 & Question & 63.15 & 89.98 & 72.32 & 69.22 & 93.26 & 82.80 & 307 \\
 & Q+q, aligned & 80.43 & 92.08 & 78.68 & 84.80 & 94.70 & 86.30 & 310 \\
 & State & 76.80 & 90.75 & 75.67 & 81.75 & 94.01 & 85.60 & 306 \\
\midrule
12 & Question & 72.23 & 90.01 & 74.16 & 78.05 & 93.88 & 84.00 & 408 \\
 & Query only & 83.24 & 91.90 & 78.43 & -- & -- & -- & 403 \\
 & Q+q, aligned & 84.39 & 92.20 & 79.01 & 88.32 & 94.40 & 85.10 & 414 \\
 & State & 83.33 & 91.67 & 77.93 & 87.62 & 94.35 & 85.30 & 416 \\
\midrule
32 & Question & 78.85 & 91.62 & 77.84 & 84.89 & 94.06 & 85.30 & 859 \\
 & Query only & 86.58 & 92.89 & 80.77 & -- & -- & -- & 852 \\
 & Q+q, aligned & 86.33 & 92.87 & 80.43 & 91.39 & 94.74 & 86.30 & 864 \\
 & State & 87.79 & 92.50 & 79.77 & 91.83 & 94.38 & 85.70 & 860 \\
\midrule
\multicolumn{2}{l}{No reranker} & 79.53 & 90.37 & 75.75 & 85.56 & 93.76 & 84.80 & 0 \\
\multicolumn{2}{l}{\sys{} (12, then 32 on 20)} & 87.17 & 92.18 & 79.52 & 91.21 & 94.85 & 86.80 & 635 \\
\bottomrule
\end{tabular}}
\caption{The search-time judge by depth and input on the MuSiQue development and test questions: recall@10 of the agent's list, recall@10 and All@10 of the final list. Development: means of two runs, query-only cells one run; test: one run per cell, two for \sys{}. ms: the judge alone on one RTX 4090, per search of 100 candidates; 12- and 32-layer Q+q times measured on the proxy judges.}
\label{tab:rquery}\label{tab:ttest}
\end{table}

\begin{table*}[!t]
\centering
\renewcommand{\arraystretch}{0.92}
\small
\setlength{\tabcolsep}{3pt}
\resizebox{\textwidth}{!}{\begin{tabular}{lcccccc}
\toprule
 & \multicolumn{2}{c}{\textbf{Agent R@10}} & \multicolumn{2}{c}{\textbf{Final R@10}} & \multicolumn{2}{c}{\textbf{Final All@10}} \\
\cmidrule(lr){2-3}\cmidrule(lr){4-5}\cmidrule(lr){6-7}
\textbf{Contrast} & \textbf{Development} & \textbf{Test} & \textbf{Development} & \textbf{Test} & \textbf{Development} & \textbf{Test} \\
\midrule
Q+q minus state, 4 layers & +3.64 [1.57, 5.81] & +4.33 [2.68, 6.05] & +0.86 [$-$0.08, 1.75] & +0.23 [$-$0.59, 1.07] & +0.84 [$-$1.17, 2.93] & +0.60 [$-$1.30, 2.60] \\
Q+q minus state, 8 layers & +3.63 [1.98, 5.26] & +3.05 [1.74, 4.45] & +1.34 [0.54, 2.13] & +0.69 [0.03, 1.38] & +3.01 [0.84, 5.18] & +0.70 [$-$0.60, 2.10] \\
Q+q minus state, 12 layers & +1.06 [$-$0.18, 2.44] & +0.70 [$-$0.24, 1.68] & +0.53 [$-$0.16, 1.25] & +0.05 [$-$0.55, 0.64] & +1.09 [$-$1.09, 3.10] & $-$0.20 [$-$1.50, 1.20] \\
Q+q minus state, 32 layers & $-$1.46 [$-$2.62, $-$0.42] & $-$0.43 [$-$1.12, 0.28] & +0.36 [$-$0.35, 1.01] & +0.36 [$-$0.21, 0.93] & +0.67 [$-$1.17, 2.51] & +0.60 [$-$0.70, 1.90] \\
\midrule
Question 4 minus no reranker & $-$28.75 [$-$31.29, $-$26.39] & $-$28.03 [$-$29.84, $-$26.09] & $-$1.34 [$-$2.42, $-$0.36] & $-$0.91 [$-$1.68, $-$0.17] & $-$4.10 [$-$6.44, $-$1.76] & $-$3.70 [$-$5.60, $-$1.80] \\
Question 8 minus no reranker & $-$16.37 [$-$18.46, $-$14.17] & $-$16.34 [$-$18.13, $-$14.50] & $-$0.39 [$-$1.35, 0.52] & $-$0.50 [$-$1.31, 0.24] & $-$3.43 [$-$5.94, $-$1.25] & $-$2.00 [$-$3.80, $-$0.40] \\
Question 12 minus no reranker & $-$7.30 [$-$9.57, $-$5.26] & $-$7.51 [$-$9.22, $-$5.89] & $-$0.36 [$-$1.28, 0.51] & +0.12 [$-$0.65, 0.88] & $-$1.59 [$-$4.02, 0.67] & $-$0.80 [$-$2.40, 0.80] \\
Question 32 minus no reranker & $-$0.68 [$-$2.75, 1.33] & $-$0.67 [$-$2.08, 0.93] & +1.25 [0.25, 2.28] & +0.30 [$-$0.53, 1.14] & +2.09 [$-$0.25, 4.35] & +0.50 [$-$1.30, 2.20] \\
State 4 minus no reranker & $-$14.24 [$-$16.68, $-$11.91] & $-$13.63 [$-$15.46, $-$11.75] & $-$0.39 [$-$1.28, 0.45] & $-$0.29 [$-$1.17, 0.57] & $-$0.59 [$-$2.76, 1.51] & $-$0.90 [$-$2.60, 0.90] \\
State 8 minus no reranker & $-$2.72 [$-$4.56, $-$0.86] & $-$3.81 [$-$5.27, $-$2.23] & +0.38 [$-$0.61, 1.37] & +0.25 [$-$0.55, 0.94] & $-$0.08 [$-$2.51, 2.26] & +0.80 [$-$0.90, 2.30] \\
State 12 minus no reranker & +3.80 [2.21, 5.42] & +2.06 [0.66, 3.33] & +1.30 [0.40, 2.22] & +0.59 [$-$0.18, 1.34] & +2.17 [0.00, 4.52] & +0.50 [$-$1.20, 2.10] \\
State 32 minus no reranker & +8.26 [6.75, 9.83] & +6.27 [5.13, 7.47] & +2.13 [1.18, 3.07] & +0.63 [$-$0.12, 1.36] & +4.01 [1.84, 6.19] & +0.90 [$-$0.60, 2.40] \\
\midrule
\sys{} minus no reranker & +7.64 [6.12, 9.12] & +5.65 [4.49, 6.84] & +1.81 [0.94, 2.73] & +1.09 [0.38, 1.82] & +3.76 [1.51, 5.94] & +2.00 [0.50, 3.50] \\
\sys{} minus state 12 & +3.85 [2.60, 5.21] & +3.60 [2.66, 4.68] & +0.52 [$-$0.20, 1.30] & +0.50 [$-$0.08, 1.06] & +1.59 [$-$0.25, 3.43] & +1.50 [0.25, 2.80] \\
\sys{} minus state 32 & $-$0.61 [$-$1.55, 0.33] & $-$0.61 [$-$1.29, 0.08] & $-$0.32 [$-$0.96, 0.28] & +0.46 [$-$0.07, 1.05] & $-$0.25 [$-$1.76, 1.17] & +1.10 [$-$0.10, 2.45] \\
\bottomrule
\end{tabular}}
\caption{Paired differences between the cells of Table~\ref{tab:ttest}, with 95\% bootstrap intervals over questions on per-question means over runs. Q+q: aligned Q+q judge.}
\label{tab:ttestdiff}
\end{table*}

\paragraph{Results.} Table~\ref{tab:rquery} gives all cells and Table~\ref{tab:ttestdiff} the paired differences. In the agent's list the Q+q judge is ahead of the state judge at 4 and 8 layers and level at 12, on both sets. At 32 layers it is 1.46 points behind on the development set ([$-$2.62, $-$0.42]) and level on test ($-$0.43 [$-$1.12, 0.28]). Retraining \sys{}'s own cascade for the query leaves its agent's list 2.55 points below \sys{} ([$-$3.92, $-$1.32]). In later-hop searches the bridge appears verbatim in 60.1\% of the agent's queries, and in part in about 70\%.

\paragraph{Why the query is enough.} For the 1{,}320 later-hop searches of \sys{}'s first development run that still lacked gold evidence, every judge scored the same 100 first-stage candidates (Figure~\ref{fig:q60}). With the bridge masked out of the query, the Q+q judge falls back to the question-only judge at 12 layers (43.5 against 42.7), and the loss is on evidence that names the bridge ($-$24.0 points there, $-$0.1 on the rest). Removing the query's relation words costs 1.1 points. On these pools the state judge is 1.54 points ahead of the Q+q judge at 12 layers ([0.47, 2.59]) and level at 32 (0.57 [$-$0.32, 1.48]); the query without the question is 6.8 and 7.3 points below the state judge.

\begin{table}[!t]
\centering
\renewcommand{\arraystretch}{0.92}
\small
\setlength{\tabcolsep}{3pt}
\resizebox{\columnwidth}{!}{\begin{tabular}{llcccccc}
\toprule
 & & \multicolumn{3}{c}{\textbf{Agent's list}} & \multicolumn{3}{c}{\textbf{Final list}} \\
\cmidrule(lr){3-5}\cmidrule(lr){6-8}
\textbf{Model} & \textbf{Layers} & \textbf{Q} & \textbf{Q+q} & \textbf{State} & \textbf{Q} & \textbf{Q+q} & \textbf{State} \\
\midrule
Qwen3.5-2B & 4 of 24 & 37.35 & 55.35 & 57.90 & 87.64 & 88.96 & 88.80 \\
 & 8 of 24 & 66.05 & 80.66 & 75.93 & 89.83 & 91.47 & 90.75 \\
 & 9 of 24 & -- & 82.19 & 78.11 & -- & 91.67 & 90.72 \\
 & 12 of 24 & 72.10 & 83.99 & 83.53 & 90.48 & 92.95 & 92.53 \\
 & 16 of 24 & 74.07 & 85.52 & 86.15 & 90.76 & 92.98 & 92.92 \\
 & 24 of 24 & 74.69 & 86.72 & 86.27 & 91.22 & 92.46 & 93.12 \\
\midrule
Gemma-3-4b-it & 8 of 34 & 57.51 & 74.05 & 64.74 & 89.77 & 90.23 & 90.23 \\
 & 12 of 34 & 68.72 & 82.09 & 81.54 & 90.69 & 91.69 & 91.29 \\
 & 17 of 34 & 73.52 & 83.75 & 82.80 & 90.75 & 91.81 & 91.76 \\
 & 34 of 34 & 74.08 & 82.04 & 84.60 & 90.84 & 90.89 & 92.38 \\
\midrule
\sys{}'s 4B & 4 of 32 & 50.78 & 68.92 & 65.29 & 89.03 & 90.84 & 89.98 \\
 & 8 of 32 & 63.15 & 80.43 & 76.80 & 89.98 & 92.08 & 90.75 \\
 & 12 of 32 & 72.23 & 84.39 & 83.33 & 90.01 & 92.20 & 91.67 \\
 & 32 of 32 & 78.85 & 86.33 & 87.79 & 91.62 & 92.87 & 92.50 \\
\midrule
No reranker & & \multicolumn{3}{c}{79.53} & \multicolumn{3}{c}{90.37} \\
\sys{} (12, then 32 on 20) & & \multicolumn{3}{c}{87.17} & \multicolumn{3}{c}{92.18} \\
\bottomrule
\end{tabular}}
\caption{Search-time judges trained from other models: recall@10 of the agent's and the final list, 598 MuSiQue development questions. 2B and Gemma cells: one run each. 4B rows (from Table~\ref{tab:rquery}) and the last two rows: means of two runs.}
\label{tab:xfam}
\end{table}

\paragraph{Other models.} We trained the same three judges from Qwen3.5-2B (24 layers) and from Gemma-3-4b-it \citep{gemma3} (34 layers), in the way of the 4B judges (Table~\ref{tab:xfam}). In all 13 cells that have both judges, the state judge is above the question-only judge, by 7.23 to 20.55 points, and the question-only judges of the 2B and of Gemma are below no reranker at every depth. The Q+q judge is ahead of the state judge at shallow depths (the 2B at 8 and 9 layers, +4.72 [2.95, 6.47] and +4.08 [2.34, 5.85]; Gemma at 8, +9.31 [6.93, 11.72]) and level in the middle. At full depth it is level for the 2B (+0.45 [$-$0.93, 1.74]) and behind for Gemma ($-$2.56 [$-$4.10, $-$1.11]). The 2B judges start from the 2B \sys{} model, which has a trained exit at layer 8; state judges trained from the public Qwen3.5-2B are level with them ($-$0.74 [$-$2.61, 1.07] at 8 layers, +1.27 [$-$0.25, 2.86] at 12). A state judge starts to help at about 10 to 12 layers in all three models: the 2B's does not at 9 layers ($-$1.42 [$-$3.29, 0.30] against no reranker) and does at 12, as does Gemma's (+2.01 [0.13, 3.85]).

\section{Ranking all searches together}
\label{sec:app-pool}\label{sec:sstage}\label{sec:jscratch}\label{sec:magpool}\label{sec:hsets}\label{sec:ext}

\begin{table}[!t]
\centering
\small
\setlength{\tabcolsep}{1.45pt}
\begin{tabular}{lcccccc}
\toprule
 & \multicolumn{3}{c}{\textbf{Development}} & \multicolumn{3}{c}{\textbf{Test}} \\
\cmidrule(lr){2-4}\cmidrule(lr){5-7}
\textbf{State read} & \textbf{R@10} & \textbf{All} & \textbf{Agent} & \textbf{R@10} & \textbf{All} & \textbf{Agent} \\
\midrule
In all stages (\sys{}) & 92.2 & 79.5 & 87.2 & 94.9 & 86.8 & 91.2 \\
Not at search & 90.3 & 74.9 & 74.4 & 93.7 & 83.6 & 80.9 \\
Not after search & 83.4 & 59.4 & 87.4 & 89.1 & 73.4 & 91.4 \\
Nowhere & 81.4 & 55.7 & 74.3 & 88.2 & 71.8 & 81.1 \\
\bottomrule
\end{tabular}
\caption{The state removed from the search-time judge, from the stages after the searches, or from both. R@10 and All@10 (All): final list; Agent: recall@10 of the agent's list.}
\label{tab:where}
\end{table}

\begin{table*}[!t]
\centering
\renewcommand{\arraystretch}{0.92}
\small
\setlength{\tabcolsep}{3pt}
\resizebox{0.85\textwidth}{!}{\begin{tabular}{llrcccc}
\toprule
 & \textbf{Hops} & \textbf{$n$} & \textbf{Nowhere (total)} & \textbf{Not at search} & \textbf{Not after search} & \textbf{Interaction} \\
\midrule
Development & all & 598 & 10.82 [9.32, 12.28] & 1.90 [1.19, 2.63] & 8.79 [7.32, 10.27] & 0.13 [$-$0.88, 1.11] \\
 & 2 & 160 & 5.62 [3.19, 8.44] & 0.16 [$-$0.61, 1.00] & 4.38 [2.03, 6.87] & 1.09 [$-$0.17, 2.64] \\
 & 3 & 200 & 9.42 [7.08, 11.95] & 2.50 [1.21, 3.90] & 7.33 [4.91, 10.03] & $-$0.42 [$-$2.17, 1.32] \\
 & 4 & 238 & 15.49 [12.92, 18.21] & 2.57 [1.25, 3.96] & 12.97 [10.65, 15.45] & $-$0.05 [$-$1.70, 1.70] \\
Test & all & 1{,}000 & 6.70 [5.67, 7.82] & 1.19 [0.64, 1.77] & 5.72 [4.74, 6.74] & $-$0.21 [$-$0.93, 0.49] \\
 & 2 & 518 & 3.62 [2.43, 4.94] & 0.14 [$-$0.36, 0.68] & 3.33 [2.22, 4.52] & 0.14 [$-$0.69, 0.97] \\
 & 3 & 316 & 7.54 [5.68, 9.37] & 2.06 [1.09, 3.16] & 6.91 [5.03, 8.79] & $-$1.42 [$-$2.65, $-$0.27] \\
 & 4 & 166 & 14.68 [11.55, 18.07] & 2.79 [0.46, 5.10] & 10.92 [7.76, 13.91] & 0.98 [$-$1.52, 3.62] \\
\bottomrule
\end{tabular}}
\caption{Loss of final recall@10 in points against \sys{} (positive: lower than \sys{}) with the state removed everywhere, only at search or only after the searches, and the interaction, by hop count (MuSiQue development and test questions).}
\label{tab:shop}
\end{table*}

\paragraph{Where the state is needed.} Table~\ref{tab:where} removes the state from the search-time judge, from the stages after the searches, or from both, and Table~\ref{tab:shop} splits the loss by hop count. The later stages account for 81\% of the recall@10 loss on the development set and 85\% on test. After the searches, 3- and 4-hop questions lose 4.96 points more than 2-hop ones on test ([2.93, 7.00]). The loss does not come from training with the state: a model trained with no chain in any stage is 9.21 points below \sys{} ([$-$10.88, $-$7.55]), and when it ranks \sys{}'s own searches it is 8.47 points below ([$-$10.09, $-$6.94]), level with \sys{}'s later stages run without the state (+0.31 [$-$1.00, 1.70]).

\begin{table}[!t]
\centering
\small
\setlength{\tabcolsep}{3pt}
\resizebox{\columnwidth}{!}{\begin{tabular}{llccc}
\toprule
\textbf{Ranker} & \textbf{Reads} & \textbf{R@5} & \textbf{R@10} & \textbf{All@10} \\
\midrule
Agent's order & & 82.15 & 87.24 & 68.06 \\
\midrule
\sys{}'s judge & question & 63.60 & 72.59 & 37.46 \\
 & + passage's own query & 75.24 & 87.83 & 66.56 \\
 & + all queries & 80.07 & 87.24 & 67.06 \\
 & + relation chain & \textbf{84.38} & \textbf{90.30} & \textbf{73.91} \\
\midrule
Qwen3-Reranker-4B & question & 61.15 & 71.53 & 36.62 \\
 & + passage's own query & 73.52 & 88.22 & 70.23 \\
 & + all queries & 76.31 & 84.82 & 62.54 \\
\midrule
No-state model & question & 67.43 & 77.19 & 47.49 \\
Query-history model & + all queries & 80.00 & 88.41 & 68.06 \\
\bottomrule
\end{tabular}}
\caption{One ranking pass over \sys{}'s pool (598 MuSiQue development questions, one run of the agent). Qwen3-Reranker-4B is untrained for this; the no-state model and the query-history model were each trained for the input they read.}
\label{tab:magpool}
\end{table}

\paragraph{Ranking \sys{}'s pool once.} We ranked the pool of the pool-ranking stage in a single pass on the 598 development questions (154.8 passages per question, with 96.43\% of the gold evidence), scoring each passage with the query whose results hold it (Table~\ref{tab:magpool}). Each passage's own query adds 15.25 points over the question for \sys{}'s judge ([13.46, 16.95]) and 16.69 for Qwen3-Reranker-4B. The relation chain adds 2.47 more ([1.57, 3.47]) and 7.36 of All@10 ([5.02, 10.03]).

\begin{table*}[!t]
\centering
\renewcommand{\arraystretch}{0.92}
\small
\setlength{\tabcolsep}{3pt}
\resizebox{0.8\textwidth}{!}{\begin{tabular}{lrcccc}
\toprule
 & & \textbf{\sys{}} & \multicolumn{3}{c}{\textbf{Change without state}} \\
\cmidrule(lr){4-6}
\textbf{Split} & \textbf{$n$} & \textbf{R@10} & \textbf{R@10} & \textbf{All@10} & \textbf{Agent R@10} \\
\midrule
\multicolumn{6}{l}{\emph{All questions}} \\
MuSiQue test & 1{,}000 & 94.85 & $-$6.70 [$-$7.82, $-$5.67] & $-$15.00 [$-$17.45, $-$12.65] & $-$10.15 [$-$11.52, $-$8.85] \\
2WikiMultihopQA & 1{,}000 & 99.90 & $-$2.95 [$-$3.58, $-$2.38] & $-$9.20 [$-$11.10, $-$7.50] & $-$12.60 [$-$13.83, $-$11.35] \\
FRAMES & 818 & 85.58 & $-$2.00 [$-$3.06, $-$1.01] & $-$3.67 [$-$6.36, $-$1.10] & $-$1.82 [$-$3.57, $-$0.11] \\
HotpotQA & 1{,}000 & 99.60 & $-$0.65 [$-$1.05, $-$0.30] & $-$1.30 [$-$2.10, $-$0.60] & $-$1.50 [$-$2.05, $-$0.95] \\
MultiHop-RAG & 2{,}255 & 81.20 & $-$0.50 [$-$1.08, 0.06] & $-$0.75 [$-$1.86, 0.31] & $-$1.90 [$-$2.52, $-$1.27] \\
\midrule
\multicolumn{6}{l}{\emph{2WikiMultihopQA, by question type}} \\
Comparison & 244 & 100.00 & 0.00 & 0.00 & 0.00 \\
Compositional & 413 & 99.76 & $-$1.82 [$-$2.74, $-$0.98] & $-$3.63 [$-$5.48, $-$1.96] & $-$14.29 [$-$16.50, $-$12.02] \\
Inference & 108 & 100.00 & $-$2.31 [$-$4.41, $-$0.53] & $-$4.63 [$-$8.83, $-$1.06] & $-$12.04 [$-$16.09, $-$8.02] \\
Bridge comparison & 235 & 100.00 & $-$8.30 [$-$10.07, $-$6.66] & $-$30.64 [$-$36.90, $-$24.88] & $-$22.98 [$-$25.12, $-$20.52] \\
\midrule
\multicolumn{6}{l}{\emph{HotpotQA, by question type}} \\
Comparison & 189 & 100.00 & 0.00 & 0.00 & 0.00 \\
Bridge & 811 & 99.51 & $-$0.80 [$-$1.29, $-$0.37] & $-$1.60 [$-$2.57, $-$0.74] & $-$1.85 [$-$2.55, $-$1.16] \\
\bottomrule
\end{tabular}}
\caption{\sys{} with the relation chain removed from every relevance judgment (agent unchanged): recall@10 of \sys{} and the change without the state in final R@10 and All@10 and agent's-list R@10, with 95\% paired bootstrap intervals over questions; overall and by question type (FRAMES: article level; MuSiQue by hop count: Table~\ref{tab:shop}). \sys{}: mean of two runs on MuSiQue, one elsewhere; without state: one run.}
\label{tab:hsets}\label{tab:htype}
\end{table*}

\paragraph{Other datasets.} Table~\ref{tab:hsets} removes the relation chain from every relevance judgment on five sets. The loss is largest on MuSiQue, whose questions are all chained, and is not significant on MultiHop-RAG. Comparison questions lose nothing; both systems are at 100 there.

\begin{table}[!t]
\centering
\small
\setlength{\tabcolsep}{2.4pt}
\begin{tabular}{llcccc}
\toprule
 & & \textbf{Agent's} & \multicolumn{3}{c}{\textbf{Question, and}} \\
\cmidrule(lr){4-6}
\textbf{Dataset} & \textbf{Agent} & \textbf{order} & \textbf{--} & \textbf{own query} & \textbf{history} \\
\midrule
MuSiQue & IRCoT & 78.5 & 77.5 & 86.0 & 86.3 \\
 & Search-R1 & 70.5 & 70.2 & 75.4 & 75.6 \\
2Wiki & IRCoT & 96.5 & 81.9 & 98.3 & 98.5 \\
 & Search-R1 & 87.4 & 81.1 & 89.0 & 88.7 \\
HotpotQA & IRCoT & 98.3 & 97.8 & 99.0 & 99.1 \\
 & Search-R1 & 91.4 & 93.2 & 93.6 & 93.6 \\
\bottomrule
\end{tabular}
\caption{Recall@10 of Qwen3-Reranker-4B, untrained, on the pooled passages of two agents' searches (1{,}000 test questions per dataset, one scoring run). Own query: each passage scored with the question and the query that retrieved it.}
\label{tab:ext2}
\end{table}

\paragraph{Other agents.} IRCoT runs with the base Qwen3.5-4B, and Search-R1 is the public 7B agent; their searches are kept fixed. We replayed the logged queries through the same search tool, kept the top 20 of every search and ranked the union (for IRCoT on the MuSiQue test questions, 57.6 passages per question with 92.57\% of the gold passages). The format of each reranker's input was chosen on the MuSiQue development questions and frozen before any test question was scored. The query history improves on the question alone in every cell of Table~\ref{tab:ext2}: by 8.79 ([7.46, 10.14]) and 5.46 points ([4.44, 6.43]) on MuSiQue, 16.62 ([15.25, 18.00]) and 7.60 ([6.53, 8.73]) on 2WikiMultihopQA, and 1.25 ([0.65, 1.80]) and 0.40 ([0.10, 0.75]) on HotpotQA. Scoring each passage with the question and its own query is as good, within 0.4 points in every cell. bge-reranker gains 2.81 points from the history on IRCoT's searches ([1.02, 4.64]).

\section{What the judges use}
\label{sec:app-judge}\label{sec:carriers}\label{sec:mech}\label{sec:chaindepth}

\begin{table}[!t]
\centering
\renewcommand{\arraystretch}{0.92}
\small
\setlength{\tabcolsep}{3pt}
\resizebox{\columnwidth}{!}{\begin{tabular}{lcccccc}
\toprule
 & \multicolumn{3}{c}{\textbf{Development set}} & \multicolumn{3}{c}{\textbf{AUC}} \\
\cmidrule(lr){2-4}\cmidrule(lr){5-7}
\textbf{State given to the judge} & \textbf{R@10} & \textbf{All@10} & \textbf{Agent} & \textbf{Constr.} & \textbf{Full} & \textbf{Exit} \\
\midrule
Chain (\sys{}) & 92.18 & 79.52 & 87.17 & 0.997 & 0.931 & 0.870 \\
Queries + chain & 93.03 & 80.94 & 87.78 & -- & 0.938 & 0.846 \\
Cited passages & 92.11 & 78.68 & 85.78 & -- & 0.921 & 0.855 \\
Query history & 91.37 & 77.01 & 85.75 & -- & 0.913 & 0.807 \\
Current query only & 91.38 & 76.59 & 84.77 & -- & 0.912 & 0.819 \\
Current query, retrained & 91.47 & 77.34 & 84.62 & -- & 0.917 & 0.825 \\
\quad also in pool ranking, repair & 89.37 & 72.58 & 84.73 & -- & 0.917 & 0.825 \\
\midrule
No state (\sys{}) & 81.36 & 55.69 & 74.31 & 0.849 & 0.867 & 0.791 \\
No state (last stage retrained) & 81.24 & 57.53 & 74.41 & 0.941 & 0.884 & 0.830 \\
No state (all stages trained) & 82.97 & 60.03 & 77.03 & 0.949 & 0.909 & -- \\
\bottomrule
\end{tabular}}
\caption{What the judge reads in place of the relation chain (variants in the text), and training without it (Appendix~\ref{sec:jscratch}). Left: final R@10 and All@10 and agent's-list R@10 on the 598 MuSiQue development questions (mean of two runs). Right: AUC of the full judge on the constructed later-hop pairs (5{,}340, 534 positive) and of the full judge and the layer-12 exit on the 13{,}160 MuSiQue later-stage pairs (1{,}316 positive), one run; no-state rows scored without the chain, the others with the input they were trained on. The indented row is the same model as the row above (same AUC), with the last query in pool ranking and repair.}
\label{tab:carriers}\label{tab:jscratch}
\end{table}

\paragraph{Other records in place of the chain.} We put other records of the search into the chain slot and repeated the last training stage for each (Table~\ref{tab:carriers}): the agent's query history, the passages the chain cites, the queries followed by the chain, or the current query alone. Query history recovers 10.01 and cited passages 10.75 of the 10.82 points that \sys{} loses without the state. Giving pool ranking and repair only the last query costs 2.10 points of recall@10 ([$-$2.91, $-$1.34]).

\paragraph{Pairs.} The constructed later-hop pairs (5{,}340; 534 positive) come from 420 held-out training questions, mostly of 2WikiMultihopQA and HotpotQA, each with the relation chain of its earlier hops. The MuSiQue pairs (13{,}160; 1{,}316 positive) come from \sys{}'s first development run: for each gold passage, the first search with a non-empty chain that does not yet cite it, with nine negatives from BM25.

\begin{table}[!t]
\centering
\renewcommand{\arraystretch}{0.92}
\small
\setlength{\tabcolsep}{2.5pt}
\resizebox{\columnwidth}{!}{\begin{tabular}{lcccccc}
\toprule
 & \multicolumn{3}{c}{\textbf{Constructed}} & \multicolumn{3}{c}{\textbf{MuSiQue}} \\
\cmidrule(lr){2-4}\cmidrule(lr){5-7}
 & \textbf{4L} & \textbf{Exit} & \textbf{Full} & \textbf{4L} & \textbf{Exit} & \textbf{Full} \\
\midrule
Intact chain (AUC) & .982 & .989 & .997 & .734 & .870 & .931 \\
\midrule
No state & $-$.361 & $-$.213 & $-$.147 & $-$.109 & $-$.080 & $-$.065 \\
(1) Bridge replaced & $-$.117 & $-$.192 & $-$.161 & $-$.060 & $-$.058 & $-$.063 \\
\quad pos.\ with bridge & $-$.119 & $-$.195 & $-$.162 & $-$.177 & $-$.160 & $-$.130 \\
\quad pos.\ without & -- & -- & -- & +.025 & +.011 & $-$.016 \\
(2) Bridge deleted & $-$.114 & $-$.149 & $-$.095 & $-$.058 & $-$.047 & $-$.033 \\
(3) Relations removed & +.001 & $-$.003 & $-$.007 & .000 & $-$.008 & $-$.015 \\
(4) Other question's & $-$.336 & $-$.272 & $-$.228 & $-$.125 & $-$.101 & $-$.103 \\
(5) Lines shuffled & $-$.001 & .000 & $-$.001 & .000 & $-$.007 & $-$.002 \\
\bottomrule
\end{tabular}}
\caption{Change in AUC under edits of the chain, for the 4-layer judge trained alone (4L), \sys{}'s exit and its full model, on pairs with a bridge entity. ``Pos.\ with bridge'': edit (1) with only those positives whose passage contains a bridge string (all negatives kept); 518 of 534 constructed and 516 of 1{,}300 MuSiQue positives. A string match (passage contains a bridge string) reaches an AUC of 0.873 [0.861, 0.884] on the constructed pairs and 0.600 [0.587, 0.612] on MuSiQue.}
\label{tab:edits}
\end{table}

\begin{table}[!t]
\centering
\renewcommand{\arraystretch}{0.92}
\footnotesize
\setlength{\tabcolsep}{2.2pt}
\begin{tabular}{lccccc}
\toprule
 & \textbf{Intact} & \textbf{None} & \textbf{Repl.} & \textbf{Del.} & \textbf{Rel.} \\
\midrule
\multicolumn{6}{l}{\emph{Constructed later-hop pairs}} \\
\sys{} & .997 & $-$.147 & $-$.161 & $-$.095 & $-$.007 \\
Base Qwen3.5-4B & .985 & $-$.107 & $-$.260 & $-$.106 & $-$.016 \\
bge-reranker & .918 & $-$.117 & $-$.204 & $-$.120 & +.063 \\
Mistral-7B & .918 & $-$.093 & $-$.224 & $-$.076 & $-$.044 \\
\midrule
\multicolumn{6}{l}{\emph{MuSiQue later-stage pairs}} \\
\sys{} & .931 & $-$.065 & $-$.063 & $-$.033 & $-$.015 \\
Base Qwen3.5-4B & .877 & $-$.063 & $-$.098 & $-$.049 & $-$.026 \\
bge-reranker & .776 & +.003 & $-$.055 & $-$.037 & +.041 \\
Mistral-7B & .787 & $-$.078 & $-$.090 & $-$.057 & $-$.035 \\
\bottomrule
\end{tabular}
\caption{The edits in models not trained for this task: AUC of each model's own score with the intact chain, and its change without the state, with the bridge replaced or deleted, and with the relation words removed. bge-reranker-v2-m3 reads the chain after the question; Mistral-7B-Instruct-v0.3 and the base model read \sys{}'s prompt and are scored by the ``yes'' minus ``no'' logit.}
\label{tab:cross}
\end{table}

\paragraph{Edits.} The bridge entities of a chain are the answers of its confirmed lines. Each edit of Table~\ref{tab:edits} is applied once per judgment: the bridge replaced by an answer of the same type from another question, bridge mentions deleted, relation words removed, another question's chain, or the lines shuffled. On the constructed pairs, replacing the bridge removes the whole effect of the state from the full judge ($-$0.161 [$-$0.174, $-$0.148], against $-$0.147 without the state). On MuSiQue 39.7\% of the positives contain a bridge string, and the dependence comes mostly from them: replacing the bridge costs 0.130 on these ([0.114, 0.147]) and 0.016 on the others ([0.008, 0.025]). Models not trained for the task depend on the bridge as well (Table~\ref{tab:cross}): replacing it lowers their own score by 0.055 to 0.260.

\paragraph{Where the bridge is read.} Copying the clean residual stream into a run with the bridge replaced \citep{meng2022rome} locates it: at the bridge's own tokens up to layer 6, at the passage tokens by layer 8, and at the scoring position only after layer 11 (exit) or from layer 20 (full model).

\begin{figure}[!htbp]
\centering
\includegraphics[width=\columnwidth]{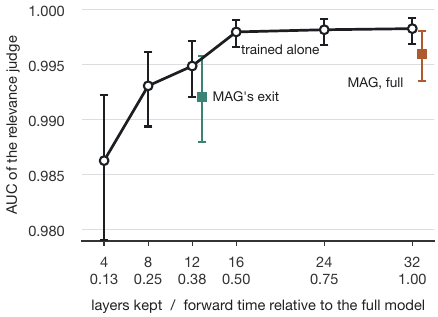}
\caption{A relevance judge truncated to the first $k$ layers of the final model and trained alone with the same pairs and loss (black; one run per depth), and \sys{}'s own exit (green) and full model (orange), trained with all roles. AUC on 2{,}000 held-out pairs (274 positive) with 95\% bootstrap intervals over questions. The second axis row is the measured forward time relative to all 32 layers.}
\label{fig:depth}
\end{figure}

\paragraph{Depth on pairs.} Figure~\ref{fig:depth} cuts the final model to its first $k$ layers and trains each judge alone on the same pairs. Repeating the last training stage with the chain removed from every example leaves the system at 81.24 recall@10 on the development set, against 92.18 with the chain.

\end{document}